\pdfoutput=1
\RequirePackage{fix-cm}

\documentclass[a4paper,twoside]{article}

\usepackage{epsfig}
\usepackage{subcaption}
\usepackage{calc}
\usepackage{amstext}
\usepackage{multicol}
\usepackage{apalike}
\makeatletter\let\bibhang\@undefined\makeatother
\usepackage{natbib}
\usepackage[bottom]{footmisc}

\usepackage[T1]{fontenc}
\usepackage{times}

\usepackage{amsmath}
\usepackage{amssymb}
\usepackage{amsthm}
\usepackage{mathtools}
\usepackage{enumitem}
\usepackage[dvipsnames]{xcolor}
\usepackage[nohyperlinks]{acronym}
\usepackage[ruled,vlined]{algorithm2e}
\usepackage{tikz}
\usepackage{pgfplots}
\pgfplotsset{compat=1.17}
\usetikzlibrary{arrows,arrows.meta,automata,backgrounds,calc,patterns,positioning,shapes,shadows}
\usepackage[hidelinks,hyperfootnotes=false]{hyperref}
\usepackage[nameinlink,capitalise]{cleveref} % load (almost) last

\DeclareTextFontCommand{\textsc}{\upshape\scshape}

\theoremstyle{definition}
\newtheorem{definition}{Definition}
\newtheorem{example}{Example}
\newtheorem{problem}{Problem}
\theoremstyle{plain}
\newtheorem{theorem}{Theorem}
\newtheorem{proposition}{Proposition}
\newtheorem{corollary}{Corollary}
\newtheorem{lemma}{Lemma}
\theoremstyle{remark}

\acrodef{acp}[ACP]{advanced colour passing}
\acrodef{bn}[BN]{Bayesian network}
\acrodef{crv}[CRV]{counting random variable}
\acrodef{fg}[FG]{factor graph}
\acrodef{lv}[logvar]{logical variable}
\acrodef{lve}[LVE]{lifted variable elimination}
\acrodef{mdp}[MDP]{Markov decision process}
\acrodefplural{mdp}[MDPs]{Markov decision processes}
\acrodef{mpdag}[MPDAG]{maximally oriented partially directed acyclic graph}
\acrodef{pcfg}[PCFG]{parametric causal factor graph}
\acrodef{pf}[parfactor]{parametric factor}
\acrodef{pfg}[PFG]{parametric factor graph}
\acrodef{ppcfg}[PPCFG]{partially directed parametric causal factor graph}
\acrodef{prv}[PRV]{parameterised random variable}
\acrodef{rv}[randvar]{random variable}
\acrodef{ve}[VE]{variable elimination}

\crefname{algocf}{Alg.}{Algs.}
\Crefname{algocf}{Algorithm}{Algorithms}
\crefname{appendix}{App.}{Apps.}
\Crefname{appendix}{Appendix}{Appendices}
\crefname{corollary}{Cor.}{Cors.}
\Crefname{corollary}{Corollary}{Corollaries}
\crefname{definition}{Def.}{Defs.}
\Crefname{definition}{Definition}{Definitions}
\crefname{example}{Ex.}{Exs.}
\Crefname{example}{Example}{Examples}
\crefname{problem}{Prob.}{Probs.}
\Crefname{problem}{Problem}{Problems}
\crefname{proposition}{Prop.}{Props.}
\Crefname{proposition}{Proposition}{Propositions}
\crefname{section}{Sec.}{Secs.}
\Crefname{section}{Section}{Sections}
\crefname{theorem}{Thm.}{Thms.}
\Crefname{theorem}{Theorem}{Theorems}

\DeclareMathOperator*{\argmin}{arg\,min}

\newcommand{\actions}{\ensuremath{\mathcal{I}}}

\newcommand{\abs}[1]{\lvert #1 \rvert}
\newcommand{\candidates}{\ensuremath{\mathcal{C}}}

\newcommand{\cost}{\ensuremath{\mathrm{cost}}}
\newcommand{\domain}[1]{\ensuremath{\mathrm{dom}(#1)}}

\newcommand{\goal}{\ensuremath{\gamma}}
\newcommand{\gr}{\ensuremath{\mathrm{gr}}}
\newcommand{\high}{\ensuremath{\mathrm{high}}}
\newcommand{\low}{\ensuremath{\mathrm{low}}}
\newcommand{\medium}{\ensuremath{\mathrm{medium}}}
\newcommand{\range}[1]{\ensuremath{\mathrm{range}(#1)}}
\newcommand{\true}{\ensuremath{\mathrm{true}}}

\newcommand{\Aut}{\mathrm{Aut}}

\newcommand{\Pa}{\mathrm{Pa}}

\pgfdeclarelayer{bg}
\pgfsetlayers{bg,main}

\tikzset{
	rv/.style={draw, ellipse},
	pf/.style={draw, rectangle, fill = gray!30},
	arc/.style = {->, >={[round,sep]Stealth}},
}

\newcommand\factorat[4]{
	\node[pf, label={#2:{#3}}](#4) at (#1) {};
}

\newcommand\pfsat[6]{
	\node[pf, xshift=-1mm, yshift=1mm](#4) at (#1) {};
	\node[pf, label={[label distance=1mm]#2:{#3}}](#5) at (#1) {};
	\node[pf, xshift=1mm, yshift=-1mm](#6) at (#1) {};
}

\usepackage{SCITEPRESS} % Load packages before this

\begin{document}

\title{Lifted Goal-Directed Causal Reasoning over Relational Models\thanks{Extended version of paper accepted to the Proceedings of the 19th International Conference on Agents and Artificial Intelligence (ICAART 2027).}}

\author{%
	\authorname{%
		Malte Luttermann\sup{1},
		Marcel Gehrke\sup{1}, and
		Ralf Möller\sup{1}
	}
	\affiliation{%
		\sup{1}Institute for Humanities-Centered Artificial Intelligence, University of Hamburg, Warburgstraße 28, Hamburg, Germany
	}
	\email{%
		\{malte.luttermann, marcel.gehrke, ralf.moeller\}@uni-hamburg.de
	}
}


\abstract{%
	An agent reasoning about how to reach a given goal should be able not only to predict the effect of a fixed intervention (i.e., action) but also to decide which interventions to perform in order to bring about a desired outcome.
	We introduce goal-directed causal queries over relational causal models, which ask for a (minimal or cost-minimal) set of actions that achieves a goal such as raising the probability of a target event above a threshold.
	Building on lifted causal inference in parametric causal factor graphs, we show that lifting collapses an otherwise exponential search over action sets: For exchangeable individuals only the number of treated individuals matters, so the search reduces to a one-dimensional count.
	We formalise four goal-directed query types: ``Whom to treat'', ``how many'', cost-minimal action sets, and top-$k$ alternatives and give a lifted algorithm answering them efficiently.
	The resulting action sets are inherently explainable as every computed action set is justified by the underlying causal structure of the model.
	Our experiments show that the lifted search needs at most $27$ causal inference calls on every instance with up to $100$ candidate individuals, whereas the number of calls of a propositional search already exceeds $5\,400$ for $14$ candidate individuals.
}

\onecolumn \maketitle \normalsize \setcounter{footnote}{0} \vfill

\section{\uppercase{Introduction}}
A fundamental capability of an intelligent agent that reasons under uncertainty is to compute the effect of an action carried out on a \ac{rv} on other \acp{rv}.
Doing so correctly requires the semantics of an intervention rather than classical conditioning: Intervening on a \ac{rv} $R$ sets $R$ to a fixed value and removes all incoming influences on $R$~\citep[Chapter~4]{Pearl2009a}, capturing that acting on the world differs from merely observing it.
Practical domains, however, comprise large numbers of objects, and reasoning about each object individually scales poorly.
Lifted models address this by representing first-order knowledge, that is, a dependency is stated once for an entire group of objects instead of being replicated object by object, and lifted inference exploits the exchangeability of objects by using a single representative per group for computations.

Bringing lifting and causal inference together, \acp{pcfg} equip such lifted relational models with causal information, so that the effect of an intervention can be estimated on a lifted level, thereby scaling to large object domains~\citep{Luttermann2024b}.
However, prior work answers an interventional query for a given intervention, i.e., it computes $P(Q \mid do(R = r))$ for a fixed action $do(R = r)$.
An agent, however, is typically faced with the inverse problem.
The agent is not told which action to take.
Instead, it must decide which actions to perform in order to achieve a goal.
For instance, consider a company whose revenue depends on the competences of its employees.
An agent does not just ask ``what happens to the revenue if we train a particular employee to increase their competence?'' but rather ``\emph{whom} and \emph{how many} employees should we train so that the revenue increases with sufficiently high probability and at the lowest possible cost?''.
Such goal-directed questions are decision problems layered on top of causal inference, and they are precisely the questions an agent should answer.
In the terminology of \citet{Russell2020a}, we thus consider a goal-based rather than a utility-based agent: An action set either achieves the goal or not, and costs only serve to choose among the action sets that achieve the goal instead of being traded off against the outcome.

Answering these goal-directed questions is challenging as the space of possible action sets grows exponentially: With $N$ candidate individuals and $m$ available actions per individual, there are $(m + 1)^N$ action sets to consider, i.e., $2^N$ if each individual is either treated or not ($m = 1$).
Our central insight is that the same exchangeability exploited by lifted inference also guides this search efficiently.
Specifically, if the candidate individuals are exchangeable, then only the number of treated individuals influences the outcome, so the exponential search over action sets collapses to a one-dimensional search over a count.
Moreover, every action set is accompanied by a causal justification, yielding explainable decisions.
Our contributions can be summarised as follows:
\begin{enumerate}
	\item We introduce goal-directed causal queries over relational causal models, i.e., a family of problems asking for action sets that achieve a goal, and formalise four instances (\cref{sec:queries}).
	\item We show that interventional exchangeability collapses the space of distinct action sets from exponential to polynomial in the number of candidate individuals and that monotone goals admit a logarithmic-time solution (\cref{sec:theory}).
	\item We give a lifted algorithm to efficiently answer the introduced goal-directed causal queries (\cref{sec:algorithm}).
	\item We empirically evaluate our proposed lifted algorithm and demonstrate that it needs at most $27$ causal inference calls on every instance with up to $100$ candidate individuals, whereas the number of calls of a propositional search grows exponentially and already exceeds $5\,400$ causal inference calls for $14$ candidate individuals (\cref{sec:evaluation}).
\end{enumerate}
Before we proceed to introduce goal-directed causal queries and solve them efficiently, we briefly position this paper in the context of related work (\cref{sec:related}) and introduce the necessary background (\cref{sec:prelims}).

\section{\uppercase{Related Work}} \label{sec:related}
Our work sits at the intersection of causal inference, lifted inference, and decision making.

Estimating causal effects using causal graphical models in combination with observational data has been studied extensively (see, e.g.,~\citealp{Spirtes2000a,Pearl2009a,Pearl2016a}).
Choosing interventions to bring about a desired outcome, rather than merely estimating a fixed intervention's effect, has been studied in propositional settings.
In algorithmic recourse, \citet{Karimi2021a} search for minimal-cost structural interventions in a causal model that flip an unfavourable prediction for a single individual to a favourable one.
In structural causal bandits, \citet{Lee2018a} exploit the causal graph to identify those sets of variables that are worth intervening on when searching for the best action.
A related body of work designs intervention sets of minimum cost, though with the different objective of learning the causal graph~\citep{Kocaoglu2017a} or identifying a causal effect~\citep{Akbari2022a}.
All of these approaches operate on a propositional level and thus do not exploit the symmetries that arise when a domain contains exchangeable objects.

To represent individual objects and the relationships between them on a first-order level, \citet{Poole2003a} introduces \aclp{pfg}, which combine relational logic and probabilistic models and allow properties to be stated for groups of exchangeable objects, together with \acl{lve} as the first exact lifted inference algorithm.
Lifting exploits the resulting symmetries to speed up inference while maintaining exact answers~\citep{Niepert2014a}.
\Acl{lve} has subsequently been refined by many researchers~\citep{DeSalvoBraz2005a,DeSalvoBraz2006a,Milch2008a,Kisynski2009a,Taghipour2013a,Braun2018a}, and the lifted junction tree algorithm has been developed to efficiently answer sets of queries~\citep{Braun2016a}.

Beyond pure probabilistic inference, lifted decision making has been studied.
\citet{Nath2009a} extend Markov logic networks by utilities to obtain a language for relational decision theory, and \citet{Apsel2011a} adapt \acl{lve} to answer maximum expected utility queries exactly.
\citet{Gehrke2019b} extend the lifted junction tree algorithm to solve the maximum expected utility problem on a lifted level and \citet{Gehrke2019c} carry this idea over to temporal models, in which an agent has to act repeatedly over time.
\citet{Braun2022a} make the resulting decision support explainable and explorable by presenting alternative action plans, which is similar in spirit to our top-$k$ query but relies on expected utilities rather than on causal effects.
For sequential decision making, first-order \aclp{mdp} avoid enumerating the state and action spaces by means of symbolic dynamic programming~\citep{Boutilier2001a,Sanner2009a} and first-order decision diagrams~\citep{Joshi2011a}, and \citet{Marwitz2025a} apply lifting to plan with concurrent actions in relational factored \aclp{mdp}.
In multi-agent systems, \citet{Braun2022b} exploit symmetries among agents in decentralised partially observable \aclp{mdp} and also raise the question of how many agents are needed to reach a minimum expected utility.
This question resembles our ``how many'' query but asks for the number of acting agents instead of the number of individuals to intervene on.
In all of these works, the effects of actions are specified as part of a decision model, e.g., by utility or transition functions, and none of them uses the semantics of an intervention in a causal model to determine the actions to achieve a goal.

Our work sits in the gap between these lines.
We build directly on \acp{pcfg}~\citep{Luttermann2024b}, which lift causal inference but only for a \emph{fixed} intervention.
Unlike the propositional approaches to choosing interventions, we exploit the exchangeability of individuals to search over counts instead of sets, and unlike the previous lifted decision-making methods, we select actions by their post-intervention distributions rather than by their expected utilities.

\section{\uppercase{Preliminaries}} \label{sec:prelims}
We next briefly recap the required notions and introduce the concept of a \ac{pcfg}~\citep{Luttermann2024b} as a lifted causal representation.
For more details, we refer the reader to \citet{Luttermann2026a}.

\begin{definition}[Parameterised Random Variable]
	Let $\boldsymbol R$, $\boldsymbol L$, and $\boldsymbol D$ be finite sets of \ac{rv} names, \ac{lv} names, and constants, respectively, where each \ac{lv} $L \in \boldsymbol L$ has a domain $\domain{L} \subseteq \boldsymbol D$, whose constants we also call the \emph{individual objects} (individuals for short) of $L$.
	A \emph{\ac{prv}} $A(L_1, \allowbreak \ldots, \allowbreak L_j)$, $j \geq 0$, combines a \ac{rv} name $A \in \boldsymbol R$ with \acp{lv} $L_1, \ldots, L_j \in \boldsymbol L$ to compactly represent a set of \acp{rv}.
	For $j = 0$, it is a propositional \ac{rv}, and $\range{A}$ denotes its possible values.
	A \emph{constraint} $C$ restricts the \acp{lv} of $A$ to a subset of their domains, written $A_{| C}$, and we omit $C$ when it imposes no restriction.
	\emph{Grounding} substitutes the \acp{lv} by admissible constants, and the resulting \acp{rv} are called the instances $\gr(A_{| C})$ of $A_{| C}$.
	For any grounding $A(\ell_1, \allowbreak \ldots, \allowbreak \ell_j)$, we denote the constant $\ell_i$ substituted for $L_i$ as its \emph{$L_i$-argument}.
\end{definition}

\begin{example}[Parameterised Random Variable] \label{ex:prv}
	For our running example, we consider the interplay between a company's revenue and the competences and salaries of its employees, respectively.
	More specifically, let $\boldsymbol R = \{Com, \allowbreak Sal, \allowbreak Rev\}$ (competence, salary, and revenue), $\boldsymbol L = \{E\}$ (employees), and $\boldsymbol D = \domain{E} = \{ann, \allowbreak bob, \allowbreak eve\}$ be the individual employees (constants).
	Combining $Com$ and $Sal$ with $E$ yields the \acp{prv} $Com(E)$ and $Sal(E)$, whereas $Rev$ is parameterless, each with range $\{\low, \allowbreak \high\}$.
	Grounding $Com(E)$ gives $\gr(Com(E)) = \{Com(ann), \allowbreak Com(bob), \allowbreak Com(eve)\}$ (i.e., the competences of the employees), where, e.g., $ann$ is the $E$-argument of $Com(ann)$.
\end{example}

Based on \acp{prv}, we now move on to define \acp{pf} and \acp{pcfg}.

\begin{definition}[Parametric Causal Factor Graph;~\citealp{Luttermann2026a}] \label{def:pcfg}
	A \emph{\ac{pcfg}} $M = (\boldsymbol A \cup \boldsymbol G, \allowbreak \boldsymbol E, \allowbreak \boldsymbol \Phi)$ consists of a graph whose nodes are partitioned into a set of \acp{prv} $\boldsymbol A = \{A_1, \allowbreak \ldots, \allowbreak A_n\}$ and a set of \ac{pf} nodes $\boldsymbol G = \{g_1, \allowbreak \ldots, \allowbreak g_m\}$, an edge set $\boldsymbol E$, and a set of function definitions $\boldsymbol \Phi$.
	Every \ac{pf} node $g_j \in \boldsymbol G$ corresponds to a function definition (\ac{pf}) $\phi_j(\mathcal A_j)_{| C} \in \boldsymbol \Phi$ (their mutual mapping is given by the index $j$) over a sequence $\mathcal A_j$ of \acp{prv} from $\boldsymbol A$, and each \ac{pf} $\phi_j(\mathcal A_j)_{| C} \colon \times_{A \in \mathcal A} \range{A} \to \mathbb{R}_{\geq 0}$ maps range values of $\mathcal A_j$ to a potential (non-negative real number), of which at least one is non-zero.
	For each $A \in \mathcal A_j$ the edge set $\boldsymbol E$ contains either an undirected edge $\{A, g_j\}$ or a directed edge $(g_j, A)$.
	Each \ac{pf} node has exactly one outgoing directed edge and $M$ is acyclic.
	The semantics of $M$ is given by grounding: With $\boldsymbol R = \gr(\boldsymbol A)$ denoting the ground \acp{rv}, $M$ encodes the full joint distribution
	\begin{align} \label{eq:model_semantics}
		P_M(\boldsymbol R = \boldsymbol r) = \frac{1}{Z} \prod_{\phi_j(\mathcal A_j)_{| C} \in \gr(\boldsymbol \Phi)} \phi_j(\boldsymbol r_j),
	\end{align}
	where $\boldsymbol r_j$ denotes a projection of the assignment $\boldsymbol r$ onto the arguments of the factor $\phi_j$ and $Z$ is the normalisation constant, which is defined as
	\begin{align}
		Z = \sum_{\boldsymbol r} \prod_{\phi_j(\mathcal A_j)_{| C} \in \gr(\boldsymbol \Phi)} \phi_j(\boldsymbol r_j).
	\end{align}
\end{definition}

A \ac{pf} may also contain a \ac{prv} $A(L)$ in \emph{count-converted} form, denoted as $\#_{L}[A(L)]$~\citep{Milch2008a,Taghipour2013a}.
The range of $\#_{L}[A(L)]$ consists of histograms specifying how many of the groundings of $A(L)$ take each value in $\range{A}$, so the \ac{pf} is not grounded with respect to $L$. Instead, all groundings of $A(L)$ are arguments of the same ground factor, whose potential depends on them only through their histogram and is thus invariant under permuting them.

Overall, $M$ simultaneously encodes a full joint distribution over $\gr(\boldsymbol A)$ and a set of causal relationships, and it is more compact than its grounded counterpart whenever the domain contains exchangeable individuals.
In this paper, we assume that the constraints of \acp{pf} coincide with the constraints of their arguments, i.e., for a \ac{pf} $\phi_j(\mathcal A_j)_{| C}$ it holds that $C$ admits exactly those groundings of $\mathcal A_j$ that are permitted by the constraints of the \acp{prv} in $\mathcal A_j$.
Note that this assumption is just for notational convenience to denote the constraints of \acp{pf} by referring to the \acp{prv} instead of the \ac{pf} and does not impose any restrictions in terms of expressiveness.

\begin{figure}[t]
	\centering
	\begin{tikzpicture}[rv/.append style={minimum height=2.2em, minimum width=5.6em}]
	\node[rv, inner sep = 1.8pt] (C) {$Com(E)$};
	\node[rv, above right = 0.2em and 3.5em of C] (R) {$Rev$};
	\node[rv, inner sep = 1.8pt, below right = 0.2em and 3.5em of C] (S) {$Sal(E)$};

	\factorat{$(C)!0.5!(R)$}{90}{$g_1$}{G2}
	\pfsat{$(C)!0.5!(S)$}{270}{$g_2$}{G3a}{G3}{G3b}

	\begin{pgfonlayer}{bg}
		\draw (C) -- (G2);
		\draw[arc] (G2) -- (R);
		\draw (C) -- (G3);
		\draw (R) -- (G3);
		\draw[arc] (G3) -- (S);
	\end{pgfonlayer}
\end{tikzpicture}
	\caption{An illustration of a \ac{pcfg} for our running example. For brevity, we omit the function definitions.}
	\label{fig:company_pcfg}
\end{figure}
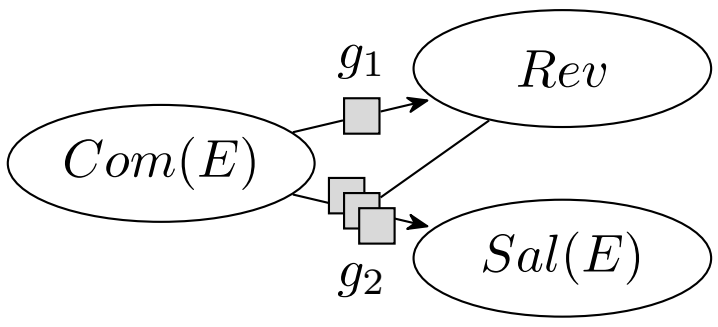

\begin{example}[Parametric Causal Factor Graph] \label{ex:model}
	\Cref{fig:company_pcfg} shows a \ac{pcfg} $M$ for our running example, with the \acp{prv} given in \cref{ex:prv}.
	The \ac{pf} $\phi_1(\#_{E}[Com(E)], \allowbreak Rev)$ encodes a dependency between competence and revenue and $\phi_2(Com(E), \allowbreak Rev, \allowbreak Sal(E))$ encodes a dependency between competence, revenue, and salary (under no constraints).
	As $Com(E)$ is count-converted in $\phi_1$, the revenue depends on the number of employees with high competence, and grounding $\phi_1$ yields a single factor over $Com(ann)$, $Com(bob)$, $Com(eve)$, and $Rev$, whereas grounding $\phi_2$ yields one factor per employee.
	Each \ac{pf} maps every assignment of range values to its arguments to a potential, which is a value compatibility specification of the assigned values.
	We omit the function definitions for brevity.
\end{example}

For the ease of presentation, each \ac{prv} contains at most one \ac{lv} in our running example.
In general, however, \acp{prv} can carry multiple \acp{lv} simultaneously.
We also omitted constraints to keep the example simple, thus rendering all employees exchangeable, but generally, there could be multiple groups of exchangeable individuals, which is then encoded via constraints on the \acp{lv} in the model.

Given a \ac{pcfg} $M$, we are able to answer interventional queries, which are defined as follows.

\begin{definition}[Interventional Query]
	An \emph{interventional query} $P(Q \mid do(R_1 = r_1, \allowbreak \ldots, \allowbreak R_k = r_k))$ asks for the distribution of a (grounded) query variable $Q$ given a joint intervention on the ground \acp{rv} $R_1, \allowbreak \ldots, \allowbreak R_k$.
	Instead of querying a distribution $Q$, a query might also ask for a specific event $Q = q$.
\end{definition}

Formally, $P(\cdot \mid do(\cdot))$ is given by the truncated product formula~\citep{Pearl2016a}, that is, the product of the conditional distributions $P_M(R \mid \Pa(R, \gr(M)))$ of all ground \acp{rv} $R$ that are not intervened on, where $\Pa(R, \gr(M))$ denotes the parents of $R$ in the ground model $\gr(M)$.

\citet{Luttermann2026a} show how such queries are answered on a lifted level: The \acp{pf} are split so that the treated individuals are separated from the remaining (still exchangeable) ones, and the post-intervention distribution is computed without grounding the entire model.
In this paper, we treat this lifted causal inference procedure as a black box and denote by $\textsc{LiftedCI}(M, Q, do(\cdot))$ a call that returns $P(Q \mid do(\cdot))$ in a \ac{pcfg} $M$.
Internally, in our implementation, \textsc{LiftedCI} removes every ground factor whose child is intervened on and renormalises the remaining product, which coincides with the truncated product formula if every ground \ac{rv} is the child of at most one ground factor, which specifies its conditional distribution.
Our results on the search-space collapse rely only on symmetries of $M$, which both computations preserve, and thus hold in either case.

\begin{figure}[t]
	\centering
	\begin{tikzpicture}[
	rv/.append style={minimum height=1.9em, minimum width=4.6em, inner sep=0pt, font=\scriptsize, fill=white},
	lbl/.style={font=\scriptsize},
	group/.style={rounded corners=4pt, dashed},
]
	\node[pf] (G1) at (0, 2.1) {};
	\node[lbl, above=-0.1em of G1] {$f_1$};

	\foreach \n/\x in {ann/-2.45, bob/0, eve/2.35} {
		\node[rv] (C\n) at (\x, 1.1) {$Com(\n)$};
		\node[pf] (G2\n) at (\x-0.85, 0) {};
		\node[lbl, above=0em of G2\n, xshift=-0.25em] {$f_2$};
		\node[rv] (S\n) at (\x+0.33, 0) {$Sal(\n)$};
	}
	\node[rv, very thick] at (Cann) {$Com(ann)$};
	\node[rv] (R) at (0, -1.5) {$Rev$};

	\begin{pgfonlayer}{bg}
		\draw[group, draw=BurntOrange, fill=BurntOrange!18] (-3.58, 1.55) rectangle (-1.22, -0.45);
		\draw[group, draw=NavyBlue, fill=NavyBlue!10] (-1.13, 1.55) rectangle (3.58, -0.45);
		\draw[arc, rounded corners=5pt] (G1) -- (-3.75, 2.1) |- (R);
		\foreach \n in {ann, bob, eve} {
			\draw (G1) -- (C\n);
			\draw (C\n) -- (G2\n);
			\draw (R) -- (G2\n);
			\draw[arc] (G2\n) -- (S\n);
		}
	\end{pgfonlayer}
\end{tikzpicture}
	\caption{The ground model $\gr(M)$ of the \ac{pcfg} from \cref{fig:company_pcfg} under the intervention $do(Com(ann) = \high)$. The treated employee (orange, left) is separated from the untreated ones (blue, right), which remain exchangeable.}
	\label{fig:ground_pcfg}
\end{figure}
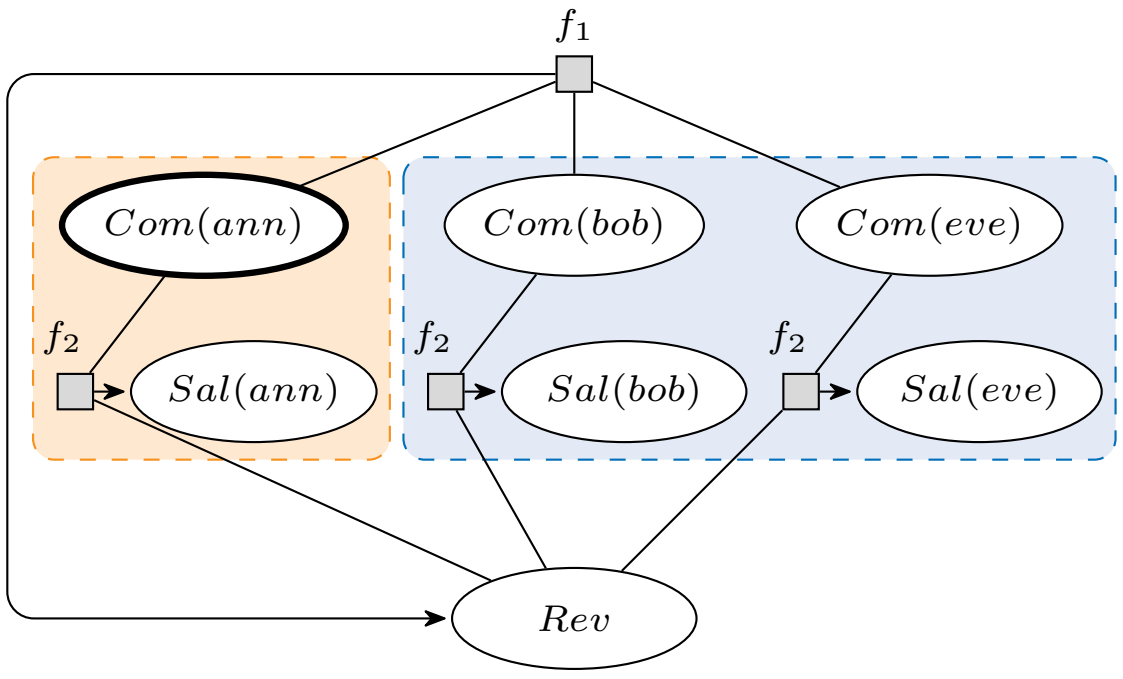

\Cref{fig:ground_pcfg} illustrates the ground model of the \ac{pcfg} from our running example (\cref{ex:model}) under the intervention $do(Com(ann) = \high)$.
As the untreated employees \emph{bob} and \emph{eve} are still exchangeable, a single representative suffices for both of them.

\section{\uppercase{Goal-Directed Causal Queries}} \label{sec:queries}
We now shift the perspective from ``what is the effect of a fixed intervention?'' to ``which intervention(s) should be performed to achieve a specific goal?''.
We first provide the notions of an action and a goal, and then define the formal query types we consider.

\begin{definition}[Action, Action Set] \label{def:action}
	An \emph{action} $\alpha \coloneqq do(A(x) = a)$ is an atomic intervention that sets a grounded \ac{prv} $A(x)$ to a value $a \in \range{A}$.
	A \emph{candidate space} $\candidates$ is a finite set of admissible actions.
	An \emph{action set} $\actions \subseteq \candidates$ is a set of actions applied jointly, denoted as $do(\actions)$, that does not assign conflicting values to the same \ac{rv}.
\end{definition}

\begin{example}[Action, Action Set]
	Consider the action $\alpha = do(Com(ann) = \high)$ that trains ann to a high competence level.
	The candidate space $\candidates = \{ do(Com(e) = \high) \mid e \in \domain{E}\}$ contains the actions of training each employee, and the action set $\actions = \{ do(Com(ann) = \high), \allowbreak do(Com(bob) = \high)\}$ trains both ann and bob at the same time.
\end{example}

\begin{definition}[Goal] \label{def:goal}
	A \emph{goal} $\goal$ is a predicate over post-intervention distributions.
	A \emph{threshold goal} for a target event $Q = q$ and threshold $\tau \in [0,1]$ is given by $\goal_{\ge\tau}(\actions) \equiv \big[\, P(Q = q \mid do(\actions)) \ge \tau \,\big]$.
	We say $\actions$ \emph{achieves} $\goal$ iff $\goal(\actions)$ holds.
\end{definition}

In general, a threshold goal could also be defined with respect to an expected value or an average causal effect, e.g., $\goal_{\ge\tau}(\actions) \equiv \big[\, \mathbb{E}[Q \mid do(\actions)] \ge \tau \,\big]$ or $\goal_{\ge\tau}(\actions) \equiv \big[\, ACE(R, Q) \ge \tau \,\big]$, where $ACE(R, Q)$ is the average causal effect of $R$ on $Q$.
For simplicity, in this paper, we focus on threshold goals with respect to a probability (\cref{def:goal}) but the presented approach generalises to other threshold goals as well.
With the notion of a goal, we define the following query types.

\begin{problem}[Goal-Achieving Action Set: ``Whom?''] \label{prob:whom}
	Given a \ac{pcfg} $M$, a candidate space $\candidates$, and a goal $\goal$, return an action set $\actions \subseteq \candidates$ with $\goal(\actions)$, or report that none exists.
	The set $\actions$ identifies \emph{whom} to treat.
\end{problem}

\begin{problem}[Cardinality-Minimal Action Set: ``How many?''] \label{prob:howmany}
	Given a \ac{pcfg} $M$, a candidate space $\candidates$, and a goal $\goal$, return $\argmin_{\actions \subseteq \candidates,\, \goal(\actions)} \abs{\actions}$, i.e., the fewest actions that achieve $\goal$.
\end{problem}

\begin{problem}[Cost-Minimal Action Set] \label{prob:cost}
	Given a \ac{pcfg} $M$, a candidate space $\candidates$, a goal $\goal$, and a cost function $\cost \colon \candidates \to \mathbb{R}^+$, return $\argmin_{\actions \subseteq \candidates,\, \goal(\actions)} \sum_{\alpha \in \actions} \cost(\alpha)$.
\end{problem}

\begin{problem}[Top-$k$ Minimal Action Sets] \label{prob:topk}
	Given a \ac{pcfg} $M$, a candidate space $\candidates$, a goal $\goal$, and an integer $k$, return the $k$ distinct action sets of smallest cardinality that each achieve $\goal$, or, given an additional cost function $\cost \colon \candidates \to \mathbb{R}^+$, return the $k$ distinct action sets of smallest cost that each achieve $\goal$, providing alternative recommendations.
\end{problem}

Note that the problems are closely related: \Cref{prob:howmany} is the special case of \cref{prob:cost} in which all actions have the same cost, so both differ only if different actions have different costs, and every solution to \cref{prob:howmany} or \cref{prob:cost} also solves \cref{prob:whom}.

\begin{example}[Goal-Achieving Action Set] \label{ex:whom}
	Consider again the candidate space $\candidates = \{ do(Com(e) = \high) \mid e \in
	\domain{E}\}$ specifying the possible training programs.
	Let $\goal_{\ge\tau}(\actions) \equiv \big[\, P(Rev = \high \mid do(\actions)) \ge \tau \,\big]$.
	\Cref{prob:whom} asks which employees to train, \cref{prob:howmany} asks how many suffice, and \cref{prob:cost} asks for the cheapest such group when training programs differ in costs (e.g., price).
\end{example}

We next take a look at how to solve the goal-directed causal queries efficiently by exploiting the exchangeability of individual objects, which allows us to collapse the search space of action sets.

\section{\uppercase{Lifting Collapses the Action Search}} \label{sec:theory}
A naive (i.e., brute-force) solver enumerates up to $2^{\abs{\candidates}}$ action sets in total.
Our key observation is that the exchangeability of objects makes most of these action sets \emph{interchangeable}: Any two action sets that set the same number of exchangeable individuals to the same value induce the same post-intervention distribution, so the search can focus on how \emph{many} individuals are treated, not \emph{which} specific ones.

Before we present the first result, we give a precise definition of the exchangeability we are interested in.

\begin{definition}[Renaming Automorphism] \label{def:renaming}
	Let $M = (\boldsymbol A \cup \boldsymbol G, \allowbreak \boldsymbol E, \allowbreak \boldsymbol \Phi)$ be a \ac{pcfg} with \acp{lv} $\boldsymbol L$.
	A \emph{renaming} is a family $\boldsymbol \pi = (\pi_L)_{L \in \boldsymbol L}$ of permutations $\pi_L$ of $\domain{L}$.
	Given a renaming $\boldsymbol \pi$, it induces a map $\sigma_{\boldsymbol \pi}$ on the ground \acp{rv} of $M$ given by
	\begin{align*}
		\sigma_{\boldsymbol \pi}(A(\ell_1, \allowbreak \ldots, \allowbreak \ell_j)) = A(\pi_{L_1}(\ell_1), \allowbreak \ldots, \allowbreak \pi_{L_j}(\ell_j))
	\end{align*}
	for each grounding $A(\ell_1, \allowbreak \ldots, \allowbreak \ell_j) \in \gr(\boldsymbol A)$ of a \ac{prv} $A(L_1, \allowbreak \ldots, \allowbreak L_j) \in \boldsymbol A$, that is, each constant $\ell_i \in \domain{L_i}$ is relabelled by the permutation $\pi_{L_i}$ belonging to the \ac{lv} $L_i$ at argument position $i$.
	We extend $\sigma_{\boldsymbol \pi}$ elementwise to sets and to ground factors by relabelling their arguments, i.e., $\sigma_{\boldsymbol \pi}(\phi(R_1, \allowbreak \ldots, \allowbreak R_k)) = \phi(\sigma_{\boldsymbol \pi}(R_1), \allowbreak \ldots, \allowbreak \sigma_{\boldsymbol \pi}(R_k))$.
	A renaming $\boldsymbol \pi$ is \emph{admissible} if the following two conditions hold:
	\begin{enumerate}[label=(\roman*), leftmargin=*]
		\item \label{item:admissible_renaming_i} $\sigma_{\boldsymbol \pi}(\gr(A_{| C})) = \gr(A_{| C})$ for every \ac{prv} $A_{| C} \in \boldsymbol A$, so that $\sigma_{\boldsymbol \pi}$ is a bijection on the ground \acp{rv} $\gr(\boldsymbol A)$ of $M$, and
		\item \label{item:admissible_renaming_ii} $\sigma_{\boldsymbol \pi}(\gr(\phi)) = \gr(\phi)$ for every \ac{pf} $\phi \in \boldsymbol \Phi$.
	\end{enumerate}
\end{definition}

We assume that the domains of distinct \acp{lv} are pairwise disjoint, so each constant belongs to exactly one \ac{lv} and is relabelled by exactly one permutation, which ensures that $\sigma_{\boldsymbol \pi}$ is well defined.
Under our assumption that the constraint of a \ac{pf} admits exactly those groundings permitted by the constraints of its arguments, \cref{item:admissible_renaming_i} and \cref{item:admissible_renaming_ii} are equivalent if no argument sequence names a constant and every \ac{prv} occurs in some \ac{pf}.
We nevertheless state both conditions because \cref{item:admissible_renaming_i} is what makes $\sigma_{\boldsymbol \pi}$ a bijection on $\gr(\boldsymbol A)$ whereas \cref{item:admissible_renaming_ii} is what preserves the factorisation of $P_M$.
As all groundings of a \ac{pf} share a potential table, an admissible renaming permutes the ground factors of $M$ while preserving their potentials (see \cref{lemma:exchangeability_construction} in \cref{app:proofs}), and we call the induced bijection $\sigma_{\boldsymbol \pi}$ an \emph{automorphism} of $M$~\citep{Bui2013a,Niepert2014a}.
We write $\Aut(M)$ for the group the automorphisms of $M$ form under composition.

Two consequences of \cref{def:renaming} are of particular importance for the upcoming results, where we write $\sigma$ for an arbitrary automorphism $\sigma_{\boldsymbol \pi} \in \Aut(M)$, as the underlying renaming $\boldsymbol \pi$ plays no further role.
First, with $\sigma(\boldsymbol r)$ denoting the assignment that gives $\sigma(R)$ the value that $\boldsymbol r$ gives $R$, every $\sigma \in \Aut(M)$ permutes the ground factors while preserving their potentials and therefore leaves the joint distribution of $M$ unchanged, that is, $P_M \circ \sigma = P_M$.
Second, as the orientation of an edge depends on the \ac{pf} node and the \ac{prv} linked by the edge (\cref{def:pcfg}), while $\sigma$ maps the groundings of a \ac{pf} to groundings of the \emph{same} \ac{pf} and the groundings of a \ac{prv} to groundings of the \emph{same} \ac{prv}, $\sigma$ preserves the directed edges of $\gr(M)$.
Hence, $\sigma$ satisfies $\Pa(\sigma(R), \gr(M)) = \sigma(\Pa(R, \gr(M)))$ for every ground \ac{rv} $R \in \gr(\boldsymbol A)$.
An automorphism thus preserves both the probability distribution and the causal structure of $M$.

\begin{example}[Renaming Automorphism] \label{ex:renaming}
	Consider the \ac{pcfg} $M$ given in \cref{ex:model} and let $\boldsymbol \pi$ be the renaming where $\pi_E$ swaps \emph{ann} and \emph{bob} while fixing \emph{eve}, so that $\sigma_{\boldsymbol \pi}$ maps $Com(ann)$ to $Com(bob)$ and $Sal(ann)$ to $Sal(bob)$ (and vice versa), while $Com(eve)$, $Sal(eve)$, and $Rev$ are mapped onto themselves.
	As $M$ imposes no constraints, $\sigma_{\boldsymbol \pi}$ is admissible: It permutes the groundings of $Com(E)$ and of $Sal(E)$, and, as it relabels the $E$-arguments of a ground factor jointly, it maps every grounding of $\phi_2$ to a grounding of the same \ac{pf} with identical potentials, e.g., $\phi_2(Com(ann), \allowbreak Rev, \allowbreak Sal(ann))$ to $\phi_2(Com(bob), \allowbreak Rev, \allowbreak Sal(bob))$ (and vice versa).
	The single grounding of $\phi_1$ is mapped onto itself, as swapping \emph{ann} and \emph{bob} does not change the histogram of competences.
	Thus, $\sigma_{\boldsymbol \pi} \in \Aut(M)$.
	Had a constraint $C$ restricted the eligible employees to $\boldsymbol C_E = \{ann, \allowbreak bob\}$, then swapping, e.g., \emph{bob} and \emph{eve} would violate (i), as it maps $Com(bob)$ to $Com(eve)$, which is no grounding of $Com(E)_{| C}$.
\end{example}

Since an automorphism $\sigma$ preserves both $P_M$ and the parent sets of $\gr(M)$, it holds that $P(\boldsymbol r \mid do(\actions)) = P(\sigma(\boldsymbol r) \mid do(\sigma(\actions)))$ for each assignment $\boldsymbol r$ and action set $\actions$.
Consequently, intervening on individuals that are exchangeable in $M$ must have the same effect on any query that the automorphism leaves unchanged.

\begin{lemma}[Interventional Exchangeability] \label{lemma:exchangeability}
	Given a \ac{pcfg} $M = (\boldsymbol A \cup \boldsymbol G, \allowbreak \boldsymbol E, \allowbreak \boldsymbol \Phi)$, let $A(L)_{| C} \in \boldsymbol A$ be a \ac{prv} with constraint $C = (L, \boldsymbol C_L)$ restricting the \ac{lv} $L$ to a subset $\boldsymbol C_L \subseteq \domain{L}$ of its domain, i.e., $\gr(A(L)_{| (L, \boldsymbol C_L)}) = \{A(\ell) \mid \ell \in \boldsymbol C_L\}$.
	Assume that every renaming that permutes $\boldsymbol C_L$, fixes $\domain{L} \setminus \boldsymbol C_L$ pointwise, and acts as the identity on every other \ac{lv} is admissible (by \cref{lemma:admissible_syntax} in \cref{app:proofs}, this holds, e.g., if every constraint in $M$ restricts its \acp{lv} independently of each other and admits either all or none of the constants in $\boldsymbol C_L$ for $L$, and no argument sequence in $M$ names a constant of $\boldsymbol C_L$).
	Further, let $\actions$ and $\actions'$ be two action sets that set the same number $n$ of groundings in $\gr(A(L)_{|C})$ to the same value $a \in \range{A(L)_{| C}}$ (i.e., $\abs{\actions} = \abs{\actions'} = n$, all actions assign the value $a$, and all treated individuals are permitted by $C$).
	Then, for any query variable $Q$ that is invariant under permutations of $\boldsymbol C_L$ (in particular, any $Q$ that is no instance of a \ac{prv} parameterised by $L$, or any instance of such a \ac{prv} whose $L$-argument lies in $\domain{L} \setminus \boldsymbol C_L$), it holds that $P(Q \mid do(\actions)) = P(Q \mid do(\actions'))$.
\end{lemma}
\begin{proof}
	Let $L_{\actions}, L_{\actions'} \subseteq \boldsymbol C_L$ denote the individuals treated by $\actions$ and $\actions'$, so $\abs{L_{\actions}} = \abs{L_{\actions'}} = n$.
	As both are size-$n$ subsets of $\boldsymbol C_L$, there is a permutation $\pi \colon \domain{L} \to \domain{L}$ (i.e., a relabelling of individuals) that fixes $\domain{L} \setminus \boldsymbol C_L$ pointwise and satisfies $\pi(L_{\actions}) = L_{\actions'}$ (where $\pi(L_{\actions}) = \{\pi(\ell) \mid \ell \in L_{\actions}\}$).
	Let $\boldsymbol \pi$ be the renaming that acts as $\pi$ on $L$ and as the identity on every other \ac{lv}, so its induced bijection $\sigma_{\boldsymbol \pi}$ relabels the $L$-argument of each ground \ac{rv} (and hence acts on the assignments to the ground \acp{rv}) and fixes every \ac{rv} not parameterised by $L$.
	Since $\pi$ permutes $\boldsymbol C_L$ and fixes $\domain{L} \setminus \boldsymbol C_L$ pointwise, $\boldsymbol \pi$ is admissible by assumption, so $\sigma_{\boldsymbol \pi}$ is an automorphism of $M$ (\cref{def:renaming}), mapping the ground factors of $M$ onto themselves while preserving their potentials (for more details, see \cref{app:proofs}).
	Consequently, it holds that $P_M \circ \sigma_{\boldsymbol \pi} = P_M$ and $\Pa(\sigma_{\boldsymbol \pi}(R), \gr(M)) = \sigma_{\boldsymbol \pi}(\Pa(R, \gr(M)))$ for every ground \ac{rv} $R \in \gr(\boldsymbol A)$.
	By construction, $\sigma_{\boldsymbol \pi}$ maps $do(\actions) = \{do(A(\ell) = a) \mid \ell \in L_{\actions}\}$ to $do(\actions')$, maps non-intervention \acp{rv} to non-intervention \acp{rv}, and satisfies $\sigma_{\boldsymbol \pi}(Q) = Q$ since $Q$ is invariant under permutations of $\boldsymbol C_L$.
	According to the truncated product formula~\citep{Pearl2016a}, for any assignment $\boldsymbol r$ consistent with $\actions$ (i.e., every assignment $\boldsymbol r$ that assigns to every \ac{rv} intervened on by $\actions$ the same value that is set by $\actions$), it holds that
	\begin{align*}
		P(\boldsymbol r \mid do(\actions)) = \prod_{R \notin \actions} P\big(\boldsymbol r_R \mid \boldsymbol r_{\Pa(R, \gr(M))}\big),
	\end{align*}
	where $\boldsymbol r_R$ and $\boldsymbol r_{\Pa(R, \gr(M))}$ denote the values assigned to $R$ and its parents by the assignment $\boldsymbol r$, respectively.
	For any assignment $\boldsymbol r$ inconsistent with $\actions$, it holds that $P(\boldsymbol r \mid do(\actions)) = 0$.
	Applying $\sigma_{\boldsymbol \pi}$ term-wise and using $P_M \circ \sigma_{\boldsymbol \pi} = P_M$ together with the parent set equivariance from above, each factor is preserved and the product over $R \notin \actions$ is reindexed bijectively to the product over $R' \notin \actions'$, while each assignment $\boldsymbol r$ consistent with $\actions$ maps to an assignment $\sigma_{\boldsymbol \pi}(\boldsymbol r)$ consistent with $\actions'$.
	Hence, we obtain $P(\boldsymbol r \mid do(\actions)) = P(\sigma_{\boldsymbol \pi}(\boldsymbol r) \mid do(\actions'))$ for every assignment $\boldsymbol r$.
	Since $\sigma_{\boldsymbol \pi}(Q) = Q$, we have $(\sigma_{\boldsymbol \pi}(\boldsymbol r))_Q = \boldsymbol r_Q$, so $\sigma_{\boldsymbol \pi}$ preserves the value assigned to $Q$.
	Marginalising onto $Q$ and re-indexing the sum by $\boldsymbol r' = \sigma_{\boldsymbol \pi}(\boldsymbol r)$ therefore yields, for every $q \in \range{Q}$,
	\allowdisplaybreaks
	\begin{align*}
		P(Q = q \mid do(\actions))
		&= \!\!\sum_{\boldsymbol r \colon \boldsymbol r_Q = q}\!\! P(\boldsymbol r \mid do(\actions)) \\
		&= \!\!\sum_{\boldsymbol r' \colon \boldsymbol r'_Q = q}\!\! P(\boldsymbol r' \mid do(\actions')) \\
		&= P(Q = q \mid do(\actions')). \qedhere
	\end{align*}
\end{proof}

We remark that the invariance of $Q$ is essential.
The invariance holds automatically for a parameterless target such as $Rev$ but fails for a query tied to a specific individual, such as $Sal(bob)$: Intervening on $bob$'s own competence acts on his salary directly, whereas intervening on another employee's competence does not, so $P(Sal(bob) \mid do(Com(bob) = \high)) \neq P(Sal(bob) \mid do(Com(ann) = \high))$ in general, even though both action sets train a single employee.
For such a $Q$, the exchangeability argument only yields $P(Sal(bob) \mid do(Com(ann) = \high)) = P(Sal(ann) \mid do(Com(bob) = \high))$, relating \emph{bob under ann's training} to \emph{ann under bob's training}, which is not the identity we need.
Intuitively, ``only the number treated matters, not which'' can hold only when the query itself does not distinguish among the exchangeable individuals.

\begin{figure}[t]
	\centering
	\begin{tikzpicture}[
	set/.style={draw, rounded corners=2pt, font=\scriptsize, inner sep=2.5pt, minimum height=1.5em, fill=white},
	count/.style={draw, circle, font=\footnotesize, inner sep=0pt, minimum size=1.7em, fill=NavyBlue!15},
	level/.style={fill=gray!15, rounded corners=4pt},
]
	\node[set] (s0) at (0, 0) {$\emptyset$};
	\node[set] (sa) at (-1.75, 1) {$\{ann\}$};
	\node[set] (sb) at (0, 1) {$\{bob\}$};
	\node[set] (se) at (1.75, 1) {$\{eve\}$};
	\node[set] (sab) at (-1.75, 2) {$\{ann, bob\}$};
	\node[set] (sae) at (0, 2) {$\{ann, eve\}$};
	\node[set] (sbe) at (1.75, 2) {$\{bob, eve\}$};
	\node[set] (sabe) at (0, 3) {$\{ann, bob, eve\}$};

	\foreach \n in {0, 1, 2, 3} {
		\node[count] (c\n) at (4.1, \n) {$\n$};
		\draw[arc, thick] (2.72, \n) -- (c\n);
	}
	\node[font=\scriptsize] at (0, 3.6) {$2^3 = 8$ action sets};
	\node[font=\scriptsize] at (4.1, 3.6) {$4$ counts $n$};

	\begin{pgfonlayer}{bg}
		\foreach \n in {0, 1, 2, 3} {
			\fill[level] (-2.67, \n-0.33) rectangle (2.67, \n+0.33);
		}
		\foreach \u/\v in {s0/sa, s0/sb, s0/se, sa/sab, sa/sae, sb/sab, sb/sbe, se/sae, se/sbe, sab/sabe, sae/sabe, sbe/sabe} {
			\draw[gray!70] (\u) -- (\v);
		}
	\end{pgfonlayer}
\end{tikzpicture}
	\caption{The search-space collapse for the running example. Each action set is denoted by the employees it trains, and all action sets training the same number $n$ of employees (i.e., within the same row) induce the same post-intervention distribution of $Rev$ given the training actions.}
	\label{fig:collapse}
\end{figure}
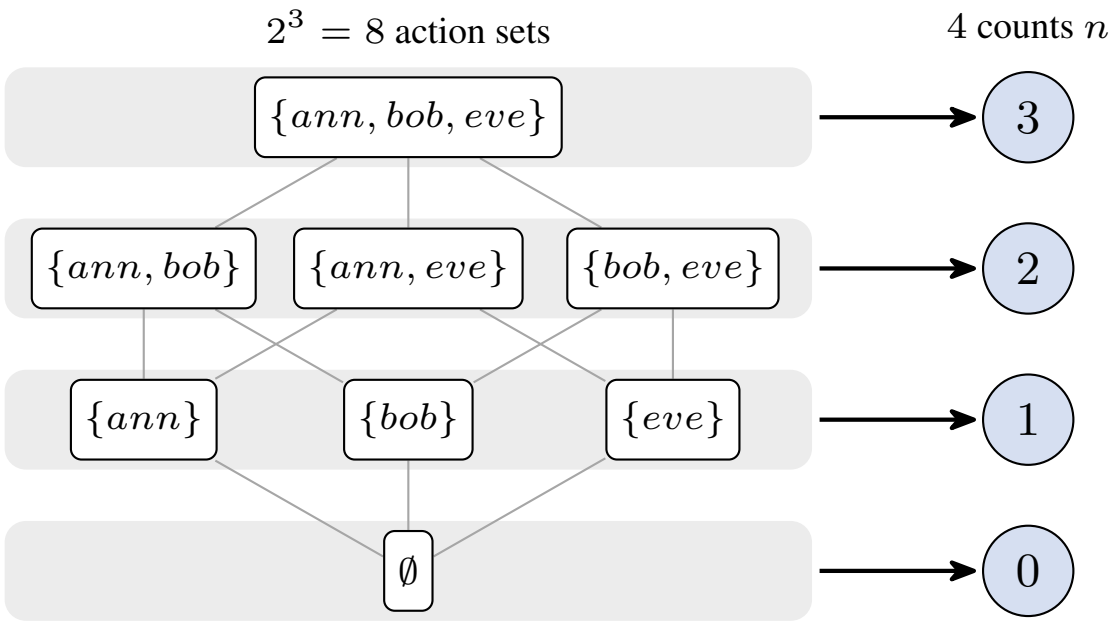

\begin{example}[Interventional Exchangeability] \label{ex:exchangeability}
	In our running example, the employees in $\domain{E} = \{ann, \allowbreak bob, \allowbreak eve\}$ are exchangeable, and the candidate space $\candidates = \{do(Com(e) = \high) \mid e \in \domain{E}\}$ trains each of them to a high competence.
	The target $Q = Rev$ is parameterless and thus invariant under permutations of $\domain{E}$, so \cref{lemma:exchangeability} applies: Training \emph{ann} has the same effect as training \emph{bob}, i.e., $P(Rev \mid do(Com(ann) = \high)) = P(Rev \mid do(Com(bob) = \high))$.
	More generally, only the number $n$ of trained employees matters, so the $2^3 = 8$ action sets collapse to the $4$ counts $n \in \{0, \allowbreak 1, \allowbreak 2, \allowbreak 3\}$.
	For instance, training $\{ann, \allowbreak bob\}$ and $\{ann, \allowbreak eve\}$ induce the same revenue distribution.
	\Cref{fig:collapse} shows an illustration of the search-space collapse.
\end{example}

\Cref{lemma:exchangeability} generalises to intervention \acp{prv} with arbitrarily many \acp{lv}, provided the actions vary a single \ac{lv} and fix the others to shared constants.
For instance, consider a \ac{prv} $Train(E, T)$, indicating that employee $E$ takes part in training program $T$ and an action set that applies the same training $t \in \domain{T}$ to a chosen set of employees.
Then, only \emph{how many} employees are trained matters, not \emph{which} ones, and the count collapse applies again.

\begin{theorem}[General Interventional Exchangeability] \label{lemma:exchangeability_generalised}
	Let $M = (\boldsymbol A \cup \boldsymbol G, \allowbreak \boldsymbol E, \allowbreak \boldsymbol \Phi)$ be a \ac{pcfg}, let $A(L_1, \allowbreak \ldots, \allowbreak L_j)_{| C} \in \boldsymbol A$ be a \ac{prv}, and let $\boldsymbol C_{L_i} \subseteq \domain{L_i}$ denote the set of constants admitted by the constraint $C$ for the \ac{lv} $L_i$, where $C$ restricts each \ac{lv} independently of the others, i.e., the admitted tuples factor as $\boldsymbol C_{L_1} \times \cdots \times \boldsymbol C_{L_j}$.
	For any \ac{lv} $L_i \in \{L_1, \allowbreak \ldots, \allowbreak L_j\}$ and fixed values $\ell_k \in \boldsymbol C_{L_k}$ for every $k \neq i$, let $\actions$ and $\actions'$ be two action sets that set the same number $n$ of groundings in $\gr(A(\ell_1, \allowbreak \ldots, \allowbreak L_i, \allowbreak \ldots, \allowbreak \ell_j)_{| C})$ to the same value (i.e., the candidate groundings are those of $A(L_1, \ldots, L_j)_{| C}$ that equal $\ell_k$ on each $L_k$, $k \neq i$, and vary only in their $L_i$-argument).
	Assume that every renaming that permutes $\boldsymbol C_{L_i}$, fixes $\domain{L_i} \setminus \boldsymbol C_{L_i}$ pointwise, and acts as the identity on every other \ac{lv} is admissible (cf.\ \cref{lemma:exchangeability}).
	Then, for any query $Q$ that is invariant under permutations of $\boldsymbol C_{L_i}$, it holds that $P(Q \mid do(\actions)) = P(Q \mid do(\actions'))$.
\end{theorem}
\begin{proof}
	Let $L_{\actions}, L_{\actions'} \subseteq \boldsymbol C_{L_i}$ denote the individuals treated by $\actions$ and $\actions'$, so $\abs{L_{\actions}} = \abs{L_{\actions'}} = n$.
	As both are size-$n$ subsets of $\boldsymbol C_{L_i}$, choose a permutation $\pi$ of $\domain{L_i}$ that fixes $\domain{L_i} \setminus \boldsymbol C_{L_i}$ pointwise and satisfies $\pi(L_{\actions}) = L_{\actions'}$, and let $\boldsymbol \pi$ be the renaming acting as $\pi$ on $L_i$ and as the identity on every other \ac{lv}, so its induced bijection $\sigma_{\boldsymbol \pi}$ relabels the $L_i$-argument of every ground \ac{rv} and leaves all other arguments unchanged.
	As in the proof of \cref{lemma:exchangeability}, since $\pi$ permutes $\boldsymbol C_{L_i}$ and fixes $\domain{L_i} \setminus \boldsymbol C_{L_i}$ pointwise, $\boldsymbol \pi$ is admissible by assumption and $\sigma_{\boldsymbol \pi}$ is an automorphism of $M$ (\cref{def:renaming}).
	Since $\sigma_{\boldsymbol \pi}$ relabels only the $L_i$-argument of each ground \ac{rv} and leaves everything else fixed, it maps each intervened grounding to the grounding with $L_i$-argument $\pi(\ell_i)$, thereby preserving its assigned value, and hence, $\sigma_{\boldsymbol \pi}$ maps $do(\actions)$ to $do(\actions')$.
	As $Q$ is invariant under permutations of $\boldsymbol C_{L_i}$, it holds that $\sigma_{\boldsymbol \pi}(Q) = Q$.
	The remainder of this proof is identical to the proof of \cref{lemma:exchangeability}, yielding $P(Q \mid do(\actions)) = P(Q \mid do(\actions'))$.
\end{proof}

The remaining \acp{lv} $L_k$, $k \neq i$, must be fixed to ensure the action sets $\actions$ and $\actions'$ treat identical numbers of individuals.
For instance, consider the action sets $\actions = \{do(Train(ann, \allowbreak t_1) = \true)$, $do(Train(ann, \allowbreak t_2) = \true)\}$ and $\actions' = \{do(Train(ann, \allowbreak t_1) = \true)$, $do(Train(bob, \allowbreak t_2) = \true)\}$: Both treat two groundings, yet training \emph{ann} twice generally differs from training \emph{ann} and \emph{bob} once each, so $P(Q \mid do(\actions)) \neq P(Q \mid do(\actions'))$.
However, if we fix $T$ to a shared program, say $T = t_1$, then $\actions = \{do(Train(ann, \allowbreak t_1) = \true)\}$ and $\actions' = \{do(Train(bob, \allowbreak t_1) = \true)\}$ treat one grounding each, and $P(Q \mid do(\actions)) = P(Q \mid do(\actions'))$ by \cref{lemma:exchangeability_generalised} (analogously, if we fix $E = ann$, then $\actions = \{do(Train(ann, \allowbreak t_1) = \true)\}$ and $\actions' = \{do(Train(ann, \allowbreak t_2) = \true)\}$ also yields $P(Q \mid do(\actions)) = P(Q \mid do(\actions'))$).

Building on \cref{lemma:exchangeability_generalised}, we next quantify how far the search space collapses.
To this end, we consider exchangeable candidate spaces that comply with the assumptions of \cref{lemma:exchangeability_generalised}, defined as follows.

\begin{definition}[Exchangeable Candidate Space] \label{def:setting}
	Let $M = (\boldsymbol A \cup \boldsymbol G, \allowbreak \boldsymbol E, \allowbreak \boldsymbol \Phi)$ be a \ac{pcfg}, let $A(L_1, \allowbreak \ldots, \allowbreak L_j)_{| C} \in \boldsymbol A$ be a \ac{prv} whose constraint $C$ restricts the \ac{lv} $L_i$ to $\boldsymbol C_{L_i} \subseteq \domain{L_i}$ independently of the remaining arguments, fix values $\ell_k \in \domain{L_k}$ for every $k \neq i$ such that $C$ admits $(\ell_1, \ldots, \ell, \ldots, \ell_j)$ for every $\ell \in \boldsymbol C_{L_i}$, and let $V \subseteq \range{A}$ be a set of action values.
	The candidate space
	\begin{align*}
		\candidates = \{ & do(A(\ell_1, \ldots, \ell, \ldots, \ell_j) = v) \mid {} \\
		& \ell \in \boldsymbol C_{L_i},\ v \in V\}
	\end{align*}
	is \emph{exchangeable} for a query variable $Q$ if every renaming that permutes $\boldsymbol C_{L_i}$, fixes $\domain{L_i} \setminus \boldsymbol C_{L_i}$ pointwise, and acts as the identity on every other \ac{lv} is admissible, and $Q$ is invariant under permutations of $\boldsymbol C_{L_i}$.
	For an exchangeable candidate space, we write $N = \abs{\boldsymbol C_{L_i}}$ for the number of candidate groundings and $m = \abs{V}$ for the number of action values.
\end{definition}

In our running example, $\candidates = \{do(Com(e) = \high) \mid e \in \domain{E}\}$ is exchangeable for $Q = Rev$ with $N = 3$ and $m = 1$.
For an exchangeable candidate space, an action set is characterised by how many candidate groundings it sets to each value.

\begin{theorem}[Search-Space Collapse] \label{th:collapse}
	Let $\candidates$ be an exchangeable candidate space for a query variable $Q$ (\cref{def:setting}).
	Then, $P(Q \mid do(\actions))$ depends on an action set $\actions \subseteq \candidates$ only through its \emph{value histogram} $(n_v)_{v \in V}$, where $n_v$ is the number of candidate groundings that $\actions$ sets to $v$ (and $N - \sum_v n_v$ groundings remain untreated).
	Consequently, $P(Q \mid do(\actions))$ takes at most $\binom{N + m}{m}$ distinct values over $\candidates$, i.e., one per histogram, rather than the $(m + 1)^N$ action sets a propositional search would enumerate.
	Thus, given an exchangeable candidate space, \cref{prob:whom} and \cref{prob:howmany} are solvable with at most $\binom{N + m}{m}$ lifted inference calls.
\end{theorem}
\begin{proof}
	Let $\actions, \actions' \subseteq \candidates$ have the same value histogram.
	Since an action set assigns no conflicting values to the same \ac{rv} (\cref{def:action}), the sets $S_v = \{\ell \in \boldsymbol C_{L_i} \mid do(A(\ell_1, \allowbreak \ldots, \allowbreak \ell, \allowbreak \ldots, \allowbreak \ell_j) = v) \in \actions\}$, $v \in V$, are pairwise disjoint and, together with the untreated individuals, partition $\boldsymbol C_{L_i}$, and the same holds for the sets $S'_v$ induced by $\actions'$.
	As $\abs{S_v} = n_v = \abs{S'_v}$ for every $v \in V$, the two partitions have blockwise equal sizes, so there is a permutation $\pi$ of $\domain{L_i}$ fixing $\domain{L_i} \setminus \boldsymbol C_{L_i}$ pointwise with $\pi(S_v) = S'_v$ for every $v \in V$ (and hence mapping untreated candidate individuals onto untreated ones).
	Let $\boldsymbol \pi$ be the renaming acting as $\pi$ on $L_i$ and as the identity on every other \ac{lv}.
	As $\candidates$ is exchangeable, $\boldsymbol \pi$ is admissible, so $\sigma_{\boldsymbol \pi}$ is an automorphism of $M$ (\cref{def:renaming}) that relabels only the $L_i$-argument of each ground \ac{rv}.
	Hence, $\sigma_{\boldsymbol \pi}$ maps $do(\actions)$ to $do(\actions')$ (each intervention $A(\ell_1, \allowbreak \ldots, \allowbreak \ell, \allowbreak \ldots, \allowbreak \ell_j) = v$ to $A(\ell_1, \allowbreak \ldots, \allowbreak \pi(\ell), \allowbreak \ldots, \allowbreak \ell_j) = v$), and $\sigma_{\boldsymbol \pi}(Q) = Q$ as $Q$ is invariant under permutations of $\boldsymbol C_{L_i}$.
	The argument in the proof of \cref{lemma:exchangeability} thus yields $P(Q \mid do(\actions)) = P(Q \mid do(\actions'))$.
	Hence, $P(Q \mid do(\actions))$ depends only on the histogram $(n_v)_{v \in V}$ and the number of such histograms is $\binom{N + m}{m}$, as they correspond to the weak compositions of $N$ into $m + 1$ parts, i.e., to the nonnegative integers $(n_v)_{v \in V}$ that sum to $N$ together with the untreated count.
	Evaluating one representative action set per histogram thus takes at most $\binom{N + m}{m}$ lifted inference calls.
	Finally, as $\abs{\actions} = \sum_{v \in V} n_v$ is determined by the histogram, goal attainment and cardinality depend on $\actions$ only through its histogram: The minimum of $\sum_{v \in V} n_v$ over the histograms whose evaluation achieves the goal $\goal$ solves \cref{prob:howmany}, and any action set realising such a histogram solves \cref{prob:whom}.
\end{proof}

We remark that \cref{th:collapse} does not restrict the number of \acp{lv} in $M$: All \acp{prv}, including the intervention \ac{prv}, may contain arbitrarily many \acp{lv} as long as the candidates vary only in $L_i$.
The theorem bounds the number of required lifted inference calls, whereas the cost of a single call depends on the structure of $M$ (including its \acp{lv}) and on whether \textsc{LiftedCI} is able to avoid grounding.

In a common special case, all actions assign the same value ($m = 1$), e.g., training any employee to a high competence.
In this special case, the histogram reduces to a single count $n \in \{0, \allowbreak \ldots, \allowbreak N\}$, so that at most $N + 1$ lifted inference calls are needed.

\begin{corollary}[Count Collapse] \label{cor:collapse}
	Let $\candidates$ be an exchangeable candidate space for a query variable $Q$ with a single action value, i.e., $V = \{a\}$, where $a \in \range{A}$ is any range value of the intervention variable $A$ in the candidate space.
	Then, $P(Q \mid do(\actions))$ depends on $\actions \subseteq \candidates$ only through the count $n = \abs{\actions} \in \{0, \allowbreak \ldots, \allowbreak N\}$ of treated groundings, giving at most $N + 1$ distinct post-intervention distributions, and \cref{prob:whom} and \cref{prob:howmany} are solvable with at most $N + 1$ lifted inference calls.
\end{corollary}
\begin{proof}
	With $m = 1$, the value histogram of an action set $\actions \subseteq \candidates$ consists of the count $n = \abs{\actions}$ alone, so \cref{th:collapse} gives at most $\binom{N + 1}{1} = N + 1$ distinct post-intervention distributions and hence at most $N + 1$ lifted inference calls.
\end{proof}

Writing $\actions_n \subseteq \candidates$ for an arbitrary action set of size $n$, \cref{cor:collapse} ensures that $f(n) = P(Q = q \mid do(\actions_n))$ is well defined on $\{0, \allowbreak \ldots, \allowbreak N\}$.
In \cref{ex:exchangeability}, for instance, the $2^3 = 8$ action sets collapse to the $4$ counts $n \in \{0, \allowbreak 1, \allowbreak 2, \allowbreak 3\}$.
As in \cref{lemma:exchangeability_generalised}, fixing the remaining \acp{lv} $L_k$, $k \neq i$, is essential: For candidates varying two \acp{lv} at once, the histogram no longer determines the post-intervention distribution, as the counterexample above shows (treating \emph{ann} twice and treating \emph{ann} and \emph{bob} once each share the histogram, yet induce different distributions).

\Cref{cor:collapse} reduces the search to evaluating $f$ at no more than $N + 1$ counts, and this reduction holds for arbitrary goals.
If the goal exhibits additional structure, even fewer evaluations suffice: In many applications, treating more individuals does not lower the probability of the target event (e.g., training more employees does not decrease the revenue), so $f$ is monotone in $n$ and a binary search over the counts can replace the linear scan.

\begin{corollary}[Monotone Goals] \label{cor:monotone}
	Under the assumptions of \cref{cor:collapse}, if $f(n) = P(Q = q \mid do(\actions_n))$ is monotone in $n$, the minimal $n$ with $f(n) \ge \tau$ can be found using $O(\log N)$ lifted inference calls.
\end{corollary}
\begin{proof}
	Assume without loss of generality that $f$ is non-decreasing, that is, treating more individuals does not lower goal attainment (if $f$ is non-increasing, the minimal $n$ is $0$ if $f(0) \ge \tau$ and does not exist otherwise, which a single lifted inference call reveals).
	Then, the predicate $n \mapsto [f(n) \ge \tau]$ is monotone, so the feasible set $\{n \mid f(n) \ge \tau\}$ is either empty or an up-set $\{n^\star, \allowbreak \ldots, \allowbreak N\}$.
	Its least element $n^\star$ can thus be located by binary search over $\{0, \allowbreak \ldots, \allowbreak N\}$, which evaluates $f$ at $O(\log N)$ counts.
	By \cref{cor:collapse}, each evaluation of $f$ is a single lifted inference call.
\end{proof}

The count collapse further simplifies the cost-minimal query: As only the number of treated individuals matters for the goal, the costs merely determine \emph{which} individuals to treat.

\begin{corollary}[Cost-Minimality Reduces to Cardinality] \label{cor:cost}
	Under the assumptions of \cref{cor:collapse}, let the candidates carry non-negative costs. Then, an optimal cost-minimal action set (\cref{prob:cost}) consists of the $n^\star$ cheapest candidates, where $n^\star$ is the minimal cardinality achieving $\goal$ (\cref{prob:howmany}).
\end{corollary}
\begin{proof}
	By \cref{cor:collapse}, whether $\goal$ is achieved depends only on the number of treated individuals.
	Let $F = \{ n \mid \goal \text{ is achieved by treating } n \text{ individuals} \}$ be the set of feasible cardinalities, so a size-$n$ action set achieves $\goal$ iff $n \in F$. For a fixed $n$, the cheapest size-$n$ action set consists of the $n$ cheapest candidates and has cost $C(n) = \sum_{i=1}^{n} c_{(i)}$, where $c_{(1)} \le \cdots \le c_{(N)}$ are the sorted costs.
	If $F = \emptyset$, no action set achieves $\goal$. Otherwise, as the costs are non-negative, $C$ is non-decreasing in $n$, so $\min_{n \in F} C(n)$ is attained at $n^\star = \min F$, which equals the cardinality-minimal solution of \cref{prob:howmany}.
	Selecting the $n^\star$ cheapest candidates therefore yields a cost-minimal action set.
\end{proof}

We next turn the theoretical results from this section into an algorithm and identify structure that further reduces the number of inference calls.

\section{\uppercase{Lifted Algorithm}} \label{sec:algorithm}
Our algorithm presented in this section answers the goal-directed queries of \cref{sec:queries} for exchangeable candidate spaces (\cref{def:setting}) without grounding the model.
We give a single procedure in \cref{alg:search} that searches the collapsed space of value histograms, establish its correctness and cost, and then show how structural properties of the goal accelerate it further.

\paragraph{Evaluating a histogram.}
Let $\candidates$ be an exchangeable candidate space for $Q$ and let $\boldsymbol h = (n_v)_{v \in V}$ be a value histogram with $\sum_{v} n_v \le N$.
To evaluate $\boldsymbol h$, we fix an arbitrary order on $\boldsymbol C_{L_i}$ and let $\actions_{\boldsymbol h} \subseteq \candidates$ be the action set that sets the groundings of the first $n_{v_1}$ individuals to $v_1$, those of the next $n_{v_2}$ individuals to $v_2$, and so on, leaving the remaining $N - \sum_v n_v$ individuals untreated.
This yields the post-intervention query value
\begin{align*}
	f(\boldsymbol h) = \textsc{LiftedCI}\big(M,\, Q = q,\, do(\actions_{\boldsymbol h})\big),
\end{align*}
which, by \cref{th:collapse}, depends only on $\boldsymbol h$ and not on \emph{which} individuals receive which value.
Moreover, \textsc{LiftedCI} separates the treated individuals from the remaining ones~\citep{Luttermann2024b}, and as the individuals receiving the same value remain exchangeable, there are at most $m + 1$ representatives of the candidate individuals in $\boldsymbol C_{L_i}$ (where $m = \abs{V}$), i.e., one representative per value and one for the untreated candidates, independent of $N$.
Hence, each evaluation of $f$ is a single lifted inference call on a model whose number of representatives of $L_i$ does not grow with $N$.
In the single-value case ($m = 1$), this is the split into treated and untreated individuals yielding the scalar $f(n)$.

\paragraph{Searching the histograms.}
\Cref{alg:search} searches for a cardinality-minimal action set that achieves a given threshold goal $\goal_{\ge\tau}$.
By \cref{th:collapse}, it suffices to enumerate the $\binom{N + m}{m}$ value histograms rather than the $(m + 1)^N$ action sets.
Enumerating the histograms in non-decreasing action count $\abs{\boldsymbol h} = \sum_v n_v$ and returning the first feasible one yields a cardinality-minimal solution, or reports infeasibility if no histogram achieves the goal.
This makes no assumption on $f$ and therefore handles non-monotone goals.
Structural assumptions that prune the search are investigated later in this section.
Expectation- or effect-based goals (\cref{def:goal}) are handled identically by replacing the probability in $f$ with the corresponding metric.

\begin{algorithm}[t]
	\SetKwInOut{Input}{Input}
	\SetKwInOut{Output}{Output}
	\SetKwFunction{Eval}{Eval}
	\SetKwProg{Fn}{Function}{:}{}
	\caption{\textsc{LiftedActionSearch}}
	\label{alg:search}
	\Input{A \ac{pcfg} $M$, an exchangeable candidate space $\candidates$ for $Q$ over $A(L_1, \ldots, L_i, \ldots, L_j)_{| C}$ with $N = \abs{\boldsymbol C_{L_i}}$ and action values $V$ (\cref{def:setting}), and a threshold goal $\goal_{\ge\tau}$ over $Q = q$.}
	\Output{A cardinality-minimal value histogram $\boldsymbol h^\star$ achieving $\goal_{\ge\tau}$, or \textsc{infeasible}.}
	\BlankLine
	\Fn{\Eval{$\boldsymbol h$}}{
		$\actions_{\boldsymbol h} \gets$ action set setting $n_v$ candidate groundings to $v$ for every $v \in V$\;
		\Return{$\textsc{LiftedCI}(M,\, Q = q,\, do(\actions_{\boldsymbol h}))$}\;
	}
	\BlankLine
	\For{$c \gets 0$ \KwTo $N$}{ \label{line:cardloop}
		\ForEach{histogram $\boldsymbol h$ with $\abs{\boldsymbol h} = c$}{ \label{line:gridloop}
			\lIf{$\Eval{$\boldsymbol h$} \ge \tau$}{\Return{$\boldsymbol h$}}
		}
	}
	\Return{\textsc{infeasible}}\;
\end{algorithm}

\begin{proposition}[Correctness and Complexity] \label{prop:complexity}
	Given an exchangeable candidate space $\candidates$ for $Q$ with $N$ candidate groundings and $m$ action values, \cref{alg:search} returns a cardinality-minimal value histogram $\boldsymbol h^\star$ achieving $\goal_{\ge\tau}$ (or correctly reports infeasibility) using at most $\binom{N + m}{m} \in O(N^m)$ calls to \textsc{LiftedCI}, each operating on a model with at most $m + 1$ representatives of the candidate individuals.
	In contrast, a propositional search evaluates up to $(m + 1)^N$ action sets.
	Specifically, in the single-value case ($m = 1$), \cref{alg:search} uses at most $N + 1$ calls instead of $2^N$.
\end{proposition}
\begin{proof}
	We first prove the correctness and afterwards continue with the complexity.

	\emph{Correctness.}
	By \cref{th:collapse}, the value $f(\boldsymbol h)$ depends only on the value histogram $\boldsymbol h$, and an action set with histogram $\boldsymbol h$ achieves $\goal_{\ge\tau}$ iff $f(\boldsymbol h) \ge \tau$.
	Every weak composition of at most $N$ into the values $V$ is the histogram of some action set, and no action set treats more than $N$ groundings, so the loop of \cref{line:cardloop,line:gridloop} covers all action sets.
	As it enumerates the histograms in non-decreasing action count $\abs{\boldsymbol h}$ and returns the first feasible one, the returned histogram is of minimum cardinality.
	If no histogram qualifies, no action set achieves $\goal_{\ge\tau}$ and the algorithm reports infeasibility.

	\emph{Complexity.}
	Each evaluation of $f$ is one \textsc{LiftedCI} call, and the loop visits each of the $\binom{N + m}{m}$ value histograms at most once.
	As the individuals receiving the same value remain exchangeable, every call operates on a model with at most one representative of the candidate individuals per value and one for the untreated candidates, that is, at most $m + 1$ in total, independent of $N$.
	A propositional solver, in contrast, ranges over all $(m + 1)^N$ action sets, as it is not able to exploit \cref{lemma:exchangeability_generalised}.
\end{proof}

\begin{figure}[t]
	\centering
	% Schematic feasibility: a histogram (b, a) is feasible iff 2b + 3a >= 6;
% costs: 1 per basic and 2 per advanced training.
\begin{tikzpicture}[
	x=1.05cm, y=0.95cm,
	hist/.style={draw, circle, inner sep=0pt, minimum size=0.75em},
	infeasible/.style={hist, fill=white},
	feasible/.style={hist, fill=NavyBlue!65},
	lbl/.style={font=\scriptsize},
]
	\draw[->, >=Stealth] (-0.35, -0.35) -- (4.75, -0.35) node[lbl, below left=0.9em and -0.6em] {$n_{\medium}$ (basic)};
	\draw[->, >=Stealth] (-0.35, -0.35) -- (-0.35, 4.6) node[lbl, above right=-0.3em and -0.8em] {$n_{\high}$ (advanced)};
	\foreach \i in {0, ..., 4} {
		\node[lbl, below] at (\i, -0.37) {$\i$};
		\node[lbl, left] at (-0.37, \i) {$\i$};
	}
	\foreach \b/\a in {0/0, 1/0, 2/0, 0/1, 1/1} {
		\node[infeasible] (h\b\a) at (\b, \a) {};
	}
	\foreach \b/\a in {3/0, 4/0, 2/1, 3/1, 0/2, 1/2, 2/2, 0/3, 1/3, 0/4} {
		\node[feasible] (h\b\a) at (\b, \a) {};
	}
	\node[draw=BrickRed, very thick, circle, minimum size=1.25em] (card) at (0, 2) {};
	\node[draw=BurntOrange, very thick, rectangle, minimum size=1.2em] (cost) at (3, 0) {};

	\begin{pgfonlayer}{bg}
		\foreach \c in {1, ..., 4} {
			\draw[dashed, gray] (0, \c) -- (\c, 0);
		}
	\end{pgfonlayer}

	% Legend
	\node[infeasible] (l1) at (2.95, 4.3) {};
	\node[lbl, right=0.5em of l1] {$f(\boldsymbol h) < \tau$};
	\node[feasible] (l2) at (2.95, 3.8) {};
	\node[lbl, right=0.5em of l2] {$f(\boldsymbol h) \ge \tau$};
	\node[draw=BrickRed, very thick, circle, inner sep=0pt, minimum size=0.95em] (l3) at (2.95, 3.3) {};
	\node[lbl, right=0.4em of l3] {fewest actions ($\boldsymbol h^\star$)};
	\node[draw=BurntOrange, very thick, rectangle, inner sep=0pt, minimum size=0.9em] (l4) at (2.95, 2.8) {};
	\node[lbl, right=0.4em of l4] {lowest cost};
\end{tikzpicture}
	\caption{A schematic example of the collapsed search space for $N = 4$ employees and the action values $V = \{\medium, \high\}$, where an advanced training costs twice as much as a basic one. Each point is one of the $\binom{6}{2} = 15$ value histograms (instead of $3^4 = 81$ action sets), and \cref{alg:search} visits them along the dashed diagonals of equal action count $\abs{\boldsymbol h}$, starting at the origin.}
	\label{fig:histogram_grid}
\end{figure}
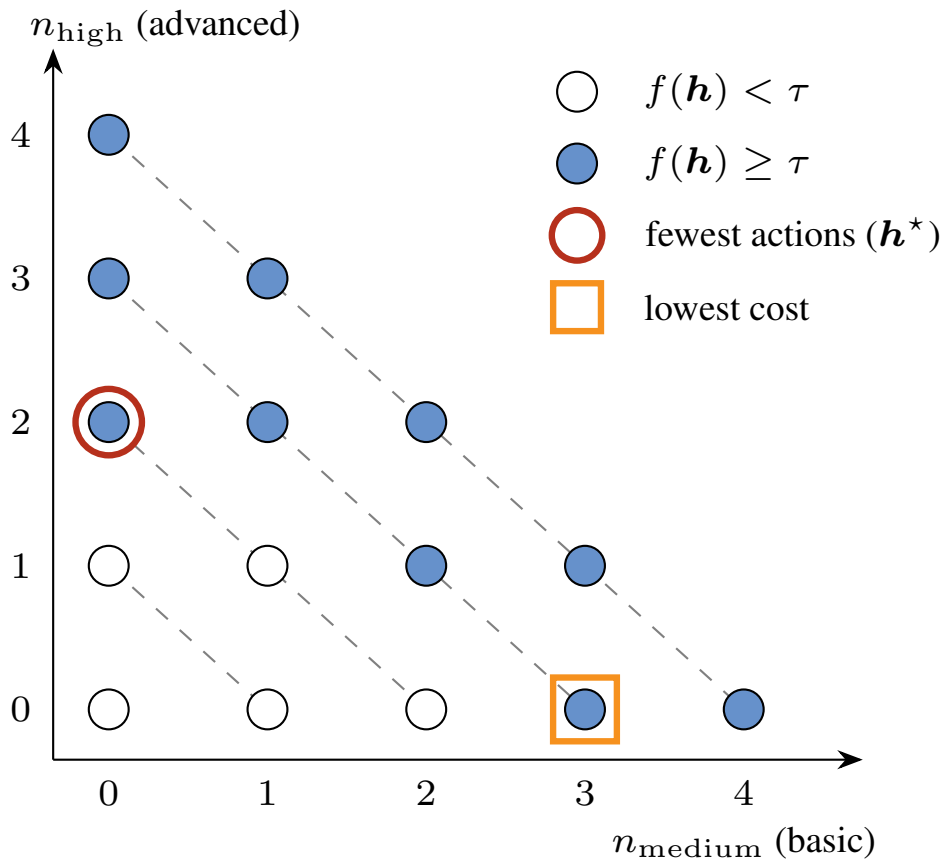

\paragraph{From histograms to concrete action sets.}
\Cref{alg:search} returns \emph{how many} of the candidate groundings should be set to each value.
For the ``whom'' query (\cref{prob:whom}), any action set realising $\boldsymbol h^\star$ is a valid witness, since by \cref{th:collapse} such action sets are interchangeable.
As $\boldsymbol h^\star$ is cardinality-minimal (\cref{prop:complexity}), every such action set is also a solution to the ``how many'' query (\cref{prob:howmany}), with $\abs{\boldsymbol h^\star}$ being the minimum number of actions.
For the cost-minimal query (\cref{prob:cost}), the single-value case ($m = 1$) reduces to selecting the $n^\star$ cheapest candidates (\cref{cor:cost}).
For several action values, however, a cost-minimal action set does not necessarily realise $\boldsymbol h^\star$, as a larger number of cheaper actions might achieve the same goal at a lower total cost (e.g., two basic trainings might be cheaper than a single advanced training).
\Cref{fig:histogram_grid} illustrates such a situation, where two advanced trainings achieve the goal with the fewest actions but three basic trainings achieve it at a lower cost.
Similarly, the $k$ best action sets (\cref{prob:topk}) might realise different histograms.
For these queries, we therefore let the loop of \cref{alg:search} continue after the first feasible histogram to collect the set $\mathcal H$ of \emph{all} histograms achieving $\goal_{\ge\tau}$, and then compare the cheapest realisations across $\mathcal H$.
Thus, a search over the collapsed space of histograms answers all four goal-directed query types.

\begin{proposition}[Cost-Minimal and Top-$k$ Queries] \label{prop:topk}
	Let $\candidates$ be an exchangeable candidate space for $Q$ with $N$ candidate groundings and $m$ action values, and let the candidate actions carry non-negative additive costs.
	The $k$ cheapest distinct action sets achieving $\goal_{\ge\tau}$ (\cref{prob:topk}), and hence, for $k = 1$, a cost-minimal action set (\cref{prob:cost}), can be computed with at most $\binom{N + m}{m}$ calls to \textsc{LiftedCI} and additional time polynomial in $N$ and $k$ for a fixed $m$.
\end{proposition}
\begin{proof}
	By \cref{th:collapse}, an action set achieves $\goal_{\ge\tau}$ iff its histogram is contained in $\mathcal H$, and computing $\mathcal H$ requires one \textsc{LiftedCI} call for each of the $\binom{N + m}{m}$ histograms.
	As every action set realises exactly one histogram, the $k$ cheapest action sets achieving $\goal_{\ge\tau}$ are contained in the union of the $k$ cheapest realisations of each $\boldsymbol h \in \mathcal H$, so it suffices to enumerate these realisations and to return the $k$ cheapest among them.
	A realisation of $\boldsymbol h$ assigns to each candidate individual a value $v \in V$ or no action such that the per-value counts match $\boldsymbol h$, and its cost is the sum of the assigned action costs, where we treat no action as an additional value $\bot$ with $N - \abs{\boldsymbol h}$ occurrences.
	As distinct realisations correspond to distinct action sets, enumerating the $k$ cheapest realisations of $\boldsymbol h$ yields $k$ distinct action sets.
	The cheapest realisation is a minimum-cost assignment of the $N$ individuals to $N$ slots, namely $n_v$ slots for each value $v \in V$ and $N - \abs{\boldsymbol h}$ slots for $\bot$, where assigning an individual to a slot of $v$ costs the cost of the corresponding action and a slot for $\bot$ costs nothing.
	As slots of the same value are interchangeable, distinct assignments may yield the same realisation, so we apply the partitioning scheme of Murty's ranking algorithm~\citep{Murty1968,Lawler1972} to pairs of individuals and values instead of individuals and slots.
	Each subproblem prescribes a value for some individual and excludes some values for others, and after its cheapest realisation $g$ is output, we fix an order $\ell_1, \ldots, \ell_N$ of the individuals and create, for every $t \in \{1, \ldots, N\}$, the subproblem that additionally prescribes the values $g(\ell_1), \ldots, g(\ell_{t-1})$ and excludes the value $g(\ell_t)$ for $\ell_t$.
	These subproblems partition the realisations of the current subproblem except for $g$, so every realisation is output at most once.
	Thus, at most $N$ subproblems arise per output, i.e., $O(kN)$ subproblems per histogram, and each subproblem is an assignment problem in which prescribing (resp.\ excluding) a value for an individual allows (resp.\ forbids) all slots of this value, which is solvable in time polynomial in $N$ (e.g., by applying the Hungarian algorithm~\citep{Kuhn1955,Munkres1957}).
	As $\abs{\mathcal H} \le \binom{N + m}{m} \in O(N^m)$, the total time is polynomial in $N$ and $k$ for a fixed $m$.
\end{proof}

With unit costs, \cref{prop:topk} also covers the variant of the top-$k$ query (\cref{prob:topk}) that ranks action sets by cardinality.
As \Cref{alg:search} makes no assumption on $f$, it evaluates up to $\binom{N + m}{m}$ histograms in the worst case.
Structural properties of the goal prune this search.

\paragraph{Monotone goals.}
If $f$ is monotone in the number of treated individuals (treating more cannot lower goal attainment), the threshold is located by binary search rather than a scan, reducing the $N + 1$ evaluations of the single-value case to $O(\log N)$ evaluations (\cref{cor:monotone}).
For several action values, monotonicity in each count $n_v$ renders the feasible histograms an up-set whose minimal (Pareto) frontier can be traced without enumerating all histograms.

We next conduct an empirical evaluation to assess the practical benefits of our theoretical results.

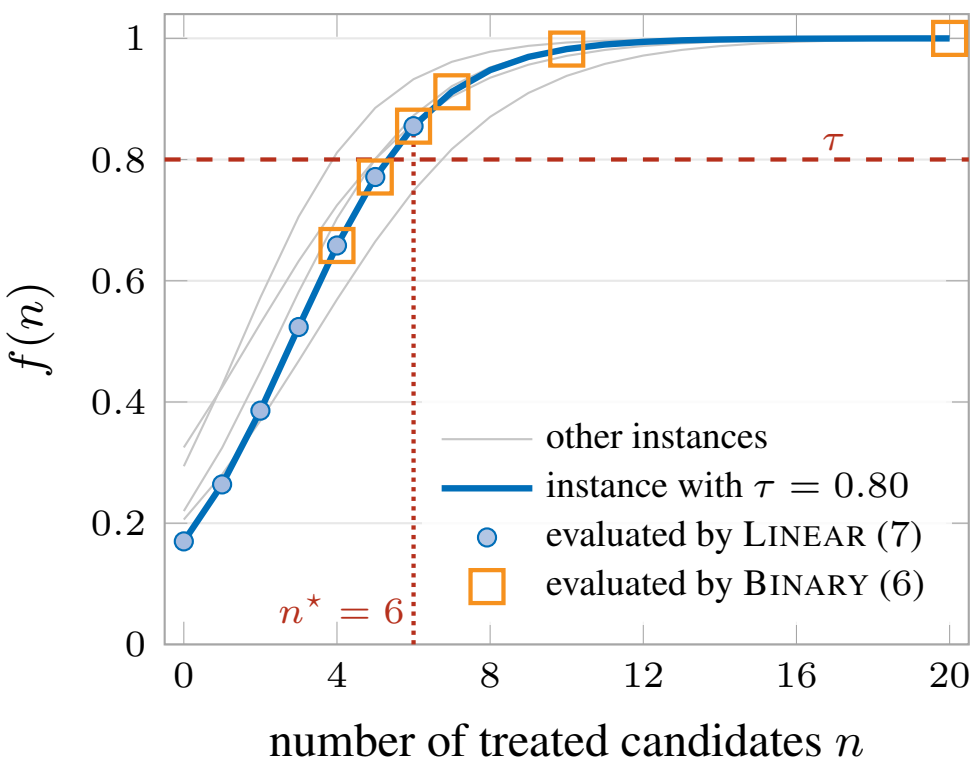
\begin{figure*}[t]
	\centering
	\begin{subfigure}[b]{0.5\textwidth}
		\centering
		% f(n) = P(Rev = 1 | do(train n employees)) on the five m = 1 instances with N = 20,
% computed by the lifted engine of the experiments. Generated by code/results/make_figures.py.
\begin{tikzpicture}
	\begin{axis}[
		width=6.9cm, height=5.75cm,
		xmin=-0.5, xmax=20.5, ymin=0, ymax=1.04,
		xtick={0, 4, 8, 12, 16, 20}, ytick={0, 0.2, 0.4, 0.6, 0.8, 1},
		yticklabel style={/pgf/number format/fixed, /pgf/number format/precision=1},
		xlabel={number of treated candidates $n$}, ylabel={$f(n)$},
		label style={font=\small}, tick label style={font=\scriptsize},
		axis line style={gray!70}, tick style={gray!70},
		ymajorgrids, grid style={gray!18},
		legend style={font=\scriptsize, draw=none, fill=white, fill opacity=0.85, text opacity=1, at={(0.98,0.03)}, anchor=south east, row sep=-1pt},
		legend cell align=left,
		clip=false,
	]
		\addplot[gray!45, thin, forget plot] coordinates {(0,0.325) (1,0.424) (2,0.5296) (3,0.6325) (4,0.7246) (5,0.8009) (6,0.8602) (7,0.9039) (8,0.935) (9,0.9565) (10,0.9711) (11,0.9809) (12,0.9874) (13,0.9917) (14,0.9946) (15,0.9965) (16,0.9977) (17,0.9985) (18,0.999) (19,0.9993) (20,0.9996)};
		\addplot[gray!45, thin, forget plot] coordinates {(0,0.206) (1,0.2804) (2,0.3692) (3,0.4678) (4,0.5691) (5,0.6648) (6,0.7487) (7,0.8173) (8,0.8705) (9,0.9099) (10,0.9381) (11,0.9579) (12,0.9716) (13,0.9809) (14,0.9872) (15,0.9914) (16,0.9943) (17,0.9962) (18,0.9975) (19,0.9983) (20,0.9989)};
		\addplot[gray!45, thin, forget plot] coordinates {(0,0.22) (1,0.3244) (2,0.4497) (3,0.5817) (4,0.703) (5,0.8011) (6,0.8727) (7,0.9211) (8,0.9521) (9,0.9713) (10,0.9829) (11,0.9899) (12,0.994) (13,0.9965) (14,0.9979) (15,0.9988) (16,0.9993) (17,0.9996) (18,0.9998) (19,0.9999) (20,0.9999)};
		\addplot[gray!45, thin, forget plot] coordinates {(0,0.294) (1,0.4275) (2,0.5724) (3,0.7059) (4,0.8115) (5,0.8853) (6,0.9326) (7,0.9613) (8,0.978) (9,0.9876) (10,0.9931) (11,0.9961) (12,0.9978) (13,0.9988) (14,0.9993) (15,0.9996) (16,0.9998) (17,0.9999) (18,0.9999) (19,1) (20,1)};
		\addlegendimage{gray!45, thin} \addlegendentry{other instances}
		\addplot[NavyBlue, very thick] coordinates {(0,0.17) (1,0.264) (2,0.3857) (3,0.5237) (4,0.6582) (5,0.7712) (6,0.8551) (7,0.9118) (8,0.9476) (9,0.9694) (10,0.9823) (11,0.9898) (12,0.9942) (13,0.9967) (14,0.9981) (15,0.9989) (16,0.9994) (17,0.9996) (18,0.9998) (19,0.9999) (20,0.9999)}; \addlegendentry{instance with $\tau = 0.80$}
		\addplot[only marks, mark=*, mark size=1.7pt, NavyBlue, fill=NavyBlue!35] coordinates {(0,0.17) (1,0.264) (2,0.3857) (3,0.5237) (4,0.6582) (5,0.7712) (6,0.8551)}; \addlegendentry{evaluated by \textsc{Linear} ($7$)}
		\addplot[only marks, mark=square, mark size=3.1pt, BurntOrange, thick] coordinates {(20,0.9999) (10,0.9823) (4,0.6582) (7,0.9118) (5,0.7712) (6,0.8551)}; \addlegendentry{evaluated by \textsc{Binary} ($6$)}
		\addplot[BrickRed, dashed, thick, domain=-0.5:20.5, samples=2, forget plot] {0.8001};
		\node[font=\scriptsize, BrickRed, anchor=south west, inner sep=1pt] at (axis cs:16.5,0.8051) {$\tau$};
		\draw[densely dotted, BrickRed, thick] (axis cs:6,0) -- (axis cs:6,0.8551);
		\node[font=\scriptsize, BrickRed, anchor=south east, inner sep=1.5pt] at (axis cs:6,0.02) {$n^\star = 6$};
	\end{axis}
\end{tikzpicture}
		\caption{$m = 1$: $f(n)$ for all five instances.}
		\label{fig:goal_function}
	\end{subfigure}
	\hfill
	\begin{subfigure}[b]{0.46\textwidth}
		\centering
		% f(h) for the m = 2 instance with N = 20 and tau = 0.8001 (model seed 1), restricted to |h| <= 8.
% Generated by code/results/make_figures.py.
\begin{tikzpicture}[x=0.5cm, y=0.5cm, lbl/.style={font=\scriptsize}]
	\fill[NavyBlue!6!white] (0,0) rectangle +(1,1);
	\fill[NavyBlue!8!white] (0,1) rectangle +(1,1);
	\fill[NavyBlue!18!white] (0,2) rectangle +(1,1);
	\fill[NavyBlue!37!white] (0,3) rectangle +(1,1);
	\fill[NavyBlue!57!white] (0,4) rectangle +(1,1);
	\fill[NavyBlue!72!white] (0,5) rectangle +(1,1);
	\fill[NavyBlue!81!white] (0,6) rectangle +(1,1);
	\fill[NavyBlue!86!white] (0,7) rectangle +(1,1);
	\fill[NavyBlue!88!white] (0,8) rectangle +(1,1);
	\fill[NavyBlue!7!white] (1,0) rectangle +(1,1);
	\fill[NavyBlue!15!white] (1,1) rectangle +(1,1);
	\fill[NavyBlue!31!white] (1,2) rectangle +(1,1);
	\fill[NavyBlue!52!white] (1,3) rectangle +(1,1);
	\fill[NavyBlue!68!white] (1,4) rectangle +(1,1);
	\fill[NavyBlue!79!white] (1,5) rectangle +(1,1);
	\fill[NavyBlue!85!white] (1,6) rectangle +(1,1);
	\fill[NavyBlue!87!white] (1,7) rectangle +(1,1);
	\fill[NavyBlue!12!white] (2,0) rectangle +(1,1);
	\fill[NavyBlue!26!white] (2,1) rectangle +(1,1);
	\fill[NavyBlue!46!white] (2,2) rectangle +(1,1);
	\fill[NavyBlue!64!white] (2,3) rectangle +(1,1);
	\fill[NavyBlue!77!white] (2,4) rectangle +(1,1);
	\fill[NavyBlue!83!white] (2,5) rectangle +(1,1);
	\fill[NavyBlue!87!white] (2,6) rectangle +(1,1);
	\fill[NavyBlue!21!white] (3,0) rectangle +(1,1);
	\fill[NavyBlue!41!white] (3,1) rectangle +(1,1);
	\fill[NavyBlue!60!white] (3,2) rectangle +(1,1);
	\fill[NavyBlue!74!white] (3,3) rectangle +(1,1);
	\fill[NavyBlue!82!white] (3,4) rectangle +(1,1);
	\fill[NavyBlue!86!white] (3,5) rectangle +(1,1);
	\fill[NavyBlue!35!white] (4,0) rectangle +(1,1);
	\fill[NavyBlue!55!white] (4,1) rectangle +(1,1);
	\fill[NavyBlue!71!white] (4,2) rectangle +(1,1);
	\fill[NavyBlue!80!white] (4,3) rectangle +(1,1);
	\fill[NavyBlue!85!white] (4,4) rectangle +(1,1);
	\fill[NavyBlue!50!white] (5,0) rectangle +(1,1);
	\fill[NavyBlue!67!white] (5,1) rectangle +(1,1);
	\fill[NavyBlue!78!white] (5,2) rectangle +(1,1);
	\fill[NavyBlue!84!white] (5,3) rectangle +(1,1);
	\fill[NavyBlue!63!white] (6,0) rectangle +(1,1);
	\fill[NavyBlue!76!white] (6,1) rectangle +(1,1);
	\fill[NavyBlue!83!white] (6,2) rectangle +(1,1);
	\fill[NavyBlue!73!white] (7,0) rectangle +(1,1);
	\fill[NavyBlue!82!white] (7,1) rectangle +(1,1);
	\fill[NavyBlue!80!white] (8,0) rectangle +(1,1);
	\draw[white, line width=0.6pt] \foreach \i in {0,...,8} { (\i,0) -- (\i,9-\i) (0,\i) -- (9-\i,\i) };
	\draw[BrickRed, very thick, line cap=round] (0,4) -- (1,4) (1,4) -- (2,4) (2,3) -- (2,4) (2,3) -- (3,3) (3,2) -- (3,3) (3,2) -- (4,2) (4,1) -- (4,2) (4,1) -- (5,1) (5,1) -- (6,1) (6,0) -- (6,1);
	\fill[black!75] (0.5,0.5) circle (1.3pt);
	\fill[black!75] (1.5,0.5) circle (1.3pt);
	\fill[black!75] (0.5,1.5) circle (1.3pt);
	\fill[black!75] (2.5,0.5) circle (1.3pt);
	\fill[black!75] (1.5,1.5) circle (1.3pt);
	\fill[black!75] (0.5,2.5) circle (1.3pt);
	\fill[black!75] (3.5,0.5) circle (1.3pt);
	\fill[black!75] (2.5,1.5) circle (1.3pt);
	\fill[black!75] (1.5,2.5) circle (1.3pt);
	\fill[black!75] (0.5,3.5) circle (1.3pt);
	\fill[black!75] (4.5,0.5) circle (1.3pt);
	\fill[black!75] (3.5,1.5) circle (1.3pt);
	\fill[black!75] (2.5,2.5) circle (1.3pt);
	\fill[black!75] (1.5,3.5) circle (1.3pt);
	\fill[black!75] (0.5,4.5) circle (1.3pt);
	\draw[BrickRed, very thick] (0.5,4.5) circle (0.36);
	\draw[gray!70] (0,0) -- (9,0) (0,0) -- (0,9);
	\node[lbl, below] at (0.5,0) {$0$}; \node[lbl, left] at (0,0.5) {$0$};
	\node[lbl, below] at (1.5,0) {$1$}; \node[lbl, left] at (0,1.5) {$1$};
	\node[lbl, below] at (2.5,0) {$2$}; \node[lbl, left] at (0,2.5) {$2$};
	\node[lbl, below] at (3.5,0) {$3$}; \node[lbl, left] at (0,3.5) {$3$};
	\node[lbl, below] at (4.5,0) {$4$}; \node[lbl, left] at (0,4.5) {$4$};
	\node[lbl, below] at (5.5,0) {$5$}; \node[lbl, left] at (0,5.5) {$5$};
	\node[lbl, below] at (6.5,0) {$6$}; \node[lbl, left] at (0,6.5) {$6$};
	\node[lbl, below] at (7.5,0) {$7$}; \node[lbl, left] at (0,7.5) {$7$};
	\node[lbl, below] at (8.5,0) {$8$}; \node[lbl, left] at (0,8.5) {$8$};
	\node[font=\small, below] at (4.5,-0.75) {$n_{\medium}$ (basic)};
	\node[font=\small, rotate=90, above] at (-0.75,4.5) {$n_{\high}$ (advanced)};
	% colour bar
	\fill[NavyBlue!6!white] (5.200,7.5) rectangle (5.303,7.95);
	\fill[NavyBlue!6!white] (5.293,7.5) rectangle (5.395,7.95);
	\fill[NavyBlue!6!white] (5.385,7.5) rectangle (5.487,7.95);
	\fill[NavyBlue!7!white] (5.478,7.5) rectangle (5.580,7.95);
	\fill[NavyBlue!7!white] (5.570,7.5) rectangle (5.673,7.95);
	\fill[NavyBlue!8!white] (5.663,7.5) rectangle (5.765,7.95);
	\fill[NavyBlue!8!white] (5.755,7.5) rectangle (5.857,7.95);
	\fill[NavyBlue!9!white] (5.848,7.5) rectangle (5.950,7.95);
	\fill[NavyBlue!10!white] (5.940,7.5) rectangle (6.043,7.95);
	\fill[NavyBlue!11!white] (6.033,7.5) rectangle (6.135,7.95);
	\fill[NavyBlue!12!white] (6.125,7.5) rectangle (6.228,7.95);
	\fill[NavyBlue!13!white] (6.218,7.5) rectangle (6.320,7.95);
	\fill[NavyBlue!14!white] (6.310,7.5) rectangle (6.412,7.95);
	\fill[NavyBlue!16!white] (6.402,7.5) rectangle (6.505,7.95);
	\fill[NavyBlue!17!white] (6.495,7.5) rectangle (6.598,7.95);
	\fill[NavyBlue!19!white] (6.588,7.5) rectangle (6.690,7.95);
	\fill[NavyBlue!20!white] (6.680,7.5) rectangle (6.783,7.95);
	\fill[NavyBlue!22!white] (6.773,7.5) rectangle (6.875,7.95);
	\fill[NavyBlue!24!white] (6.865,7.5) rectangle (6.967,7.95);
	\fill[NavyBlue!26!white] (6.957,7.5) rectangle (7.060,7.95);
	\fill[NavyBlue!28!white] (7.050,7.5) rectangle (7.152,7.95);
	\fill[NavyBlue!30!white] (7.143,7.5) rectangle (7.245,7.95);
	\fill[NavyBlue!33!white] (7.235,7.5) rectangle (7.338,7.95);
	\fill[NavyBlue!35!white] (7.328,7.5) rectangle (7.430,7.95);
	\fill[NavyBlue!38!white] (7.420,7.5) rectangle (7.522,7.95);
	\fill[NavyBlue!40!white] (7.513,7.5) rectangle (7.615,7.95);
	\fill[NavyBlue!43!white] (7.605,7.5) rectangle (7.707,7.95);
	\fill[NavyBlue!46!white] (7.697,7.5) rectangle (7.800,7.95);
	\fill[NavyBlue!49!white] (7.790,7.5) rectangle (7.893,7.95);
	\fill[NavyBlue!52!white] (7.883,7.5) rectangle (7.985,7.95);
	\fill[NavyBlue!55!white] (7.975,7.5) rectangle (8.078,7.95);
	\fill[NavyBlue!58!white] (8.068,7.5) rectangle (8.170,7.95);
	\fill[NavyBlue!61!white] (8.160,7.5) rectangle (8.263,7.95);
	\fill[NavyBlue!65!white] (8.253,7.5) rectangle (8.355,7.95);
	\fill[NavyBlue!68!white] (8.345,7.5) rectangle (8.447,7.95);
	\fill[NavyBlue!72!white] (8.438,7.5) rectangle (8.540,7.95);
	\fill[NavyBlue!76!white] (8.530,7.5) rectangle (8.633,7.95);
	\fill[NavyBlue!80!white] (8.623,7.5) rectangle (8.725,7.95);
	\fill[NavyBlue!84!white] (8.715,7.5) rectangle (8.818,7.95);
	\fill[NavyBlue!88!white] (8.808,7.5) rectangle (8.900,7.95);
	\draw[gray!70] (5.2,7.5) rectangle (8.9,7.95);
	\node[lbl, below] at (5.2,7.5) {$0.17$}; \node[lbl, below] at (8.9,7.5) {$1$};
	\node[lbl, above] at (7.050000000000001,7.95) {$f(\boldsymbol h)$};
	\draw[BrickRed, very thick] (8.009,7.38) -- ++(0,0.69); \node[lbl, below, BrickRed] at (8.009,7.5) {$\tau$};
	% legend
	\fill[black!75] (5.9,6.35) circle (1.3pt); \node[lbl, right] at (6.1,6.35) {evaluated by \textsc{Linear} ($15$)};
	\draw[BrickRed, very thick] (5.9,5.65) circle (0.3); \node[lbl, right] at (6.3,5.65) {$\boldsymbol h^\star$ (fewest actions)};
	\draw[BrickRed, very thick] (5.55,4.95) -- (6.25,4.95); \node[lbl, right] at (6.3,4.95) {boundary $f(\boldsymbol h) = \tau$};
\end{tikzpicture}
		\caption{$m = 2$: $f(\boldsymbol h)$ for $\tau = 0.80$ and $\abs{\boldsymbol h} \le 8$.}
		\label{fig:goal_histograms}
	\end{subfigure}
	\caption{Goal probability $f$ on the instances with $N = 20$, computed by \textsc{LiftedCI} (practically identical for $N = 10$ and $N = 100$). The markers show the histograms that \textsc{Linear} and \textsc{Binary} evaluate until they return $n^\star$ or $\boldsymbol h^\star$. Before its binary search over $\{0, \ldots, N\}$, \textsc{Binary} evaluates $n = N$ to check whether the goal is achievable at all.}
	\label{fig:goal}
\end{figure*}

\section{\uppercase{Empirical Evaluation}} \label{sec:evaluation}
In this section, we empirically show that lifting heavily accelerates the search over action sets.

\paragraph{Setup.}
We use our running example (with edges $Com(E) \to Rev$, $Com(E) \to Sal(E)$, and $Rev \to Sal(E)$, and all \acp{prv} having the range $\{\low, \high\}$) for evaluation.
Training an employee is modelled by the intervention $do(Com(e) = \high)$ and the goal is $P(Rev = \high \mid do(\cdot)) \ge \tau$, so the candidate space is exchangeable with a single action value ($m = 1$).
To also cover several action values, we use a variant with $\range{Com} = \{\low, \medium, \high\}$, in which an employee receives either a basic training modelled as $do(Com(e) = \medium)$ or an advanced training modelled as $do(Com(e) = \high)$, i.e., $V = \{\medium, \high\}$ and $m = 2$.
All \acp{pf} specify conditional distributions, including a prior for $Com(E)$ under which employees without training most likely have a low competence, so the ground models correspond to causal Bayesian networks.
We vary $\abs{\domain{E}} = N$ from $4$ to $100$ with five instances per size, each with randomly drawn potentials and a threshold $\tau$ drawn uniformly at random from the interval $[0.80, 0.95]$.
We compare the propositional \textsc{Ground} search over all $(m + 1)^N$ action sets (run up to $N = 14$ for $m = 1$ and $N = 10$ for $m = 2$, beyond which its enumeration is intractable) with \cref{alg:search} (\textsc{Linear}).
For $m = 1$, we additionally run its binary-search variant for monotone goals (\textsc{Binary}, \cref{cor:monotone}).
We report the mean number of causal-inference calls, which provides a hardware-independent proxy for search cost.

\begin{table}[t]
	\centering
	\footnotesize
	\setlength{\tabcolsep}{3pt}
	\caption{Mean number of causal-inference calls to find a cardinality-minimal action set over five \ac{pcfg} instances per domain size $N$, for $m = 1$ and $m = 2$ action values.}
	\label{tab:scalability}
	\begin{tabular}{r rrr rr}
		\hline
		& \multicolumn{3}{c}{$m = 1$} & \multicolumn{2}{c}{$m = 2$} \\
		$N$ & \textsc{Ground} & \textsc{Linear} & \textsc{Binary} & \textsc{Ground} & \textsc{Linear} \\
		\hline
		4   & 16      & 5.0 & 1.6 & 73      & 14.0 \\
		8   & 209     & 7.4 & 4.6 & 1\,315  & 17.6 \\
		10  & 679     & 7.4 & 4.6 & 3\,947  & 17.6 \\
		12  & 2\,016  & 7.4 & 5.0 & --      & 17.6 \\
		14  & 5\,447  & 7.4 & 5.0 & --      & 17.6 \\
		20  & --      & 7.4 & 5.6 & --      & 17.6 \\
		50  & --      & 7.4 & 6.6 & --      & 17.6 \\
		100 & --      & 7.4 & 7.6 & --      & 17.6 \\
		\hline
	\end{tabular}
\end{table}

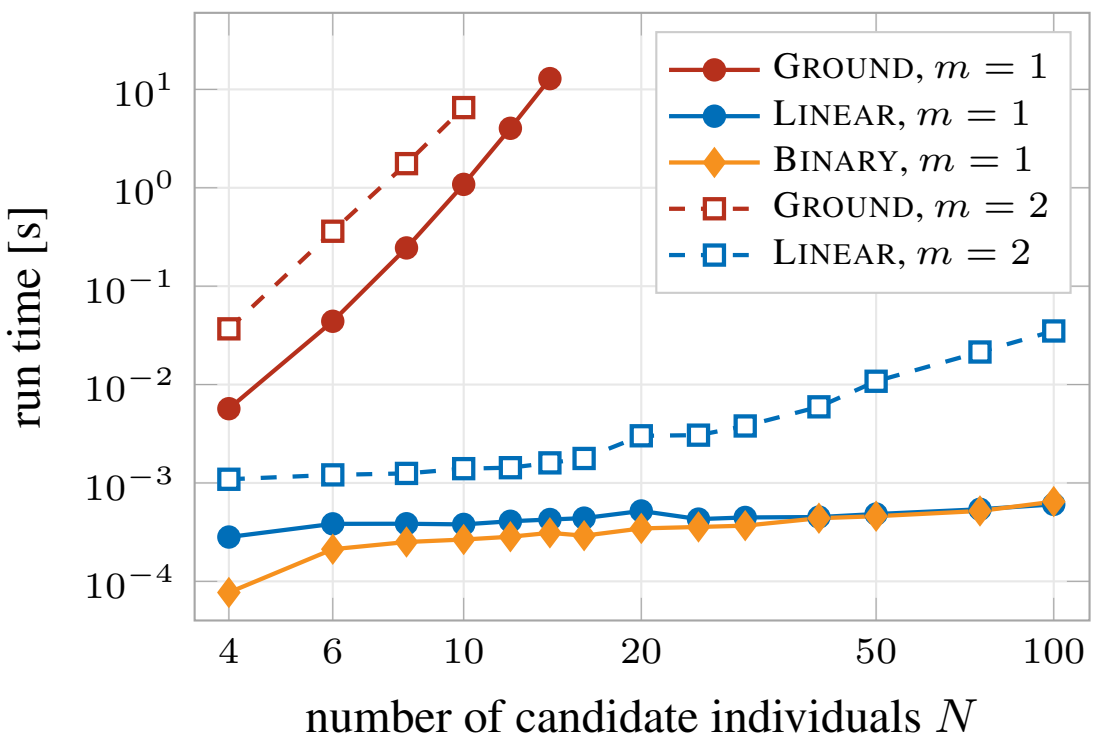
\begin{figure}[t]
	\centering
	% Median run time (in seconds) over the five instances per N, from code/results/results.csv.
% Generated by code/results/make_figures.py.
\begin{tikzpicture}
	\begin{axis}[
		width=\columnwidth, height=5.6cm,
		xmode=log, ymode=log, log basis x=10,
		xmin=3.5, xmax=115, ymin=4e-5, ymax=60,
		xtick={4, 6, 10, 20, 50, 100}, xticklabels={$4$, $6$, $10$, $20$, $50$, $100$},
		ytick={1e-4, 1e-3, 1e-2, 1e-1, 1, 10},
		yticklabels={$10^{-4}$, $10^{-3}$, $10^{-2}$, $10^{-1}$, $10^{0}$, $10^{1}$},
		xlabel={number of candidate individuals $N$}, ylabel={run time [s]},
		label style={font=\small}, tick label style={font=\scriptsize},
		axis line style={gray!70}, tick style={gray!70},
		ymajorgrids, xmajorgrids, grid style={gray!18},
		legend style={font=\scriptsize, draw=gray!40, fill=white, at={(0.98,0.97)}, anchor=north east, row sep=-1.5pt, inner sep=2pt},
		legend cell align=left, minor tick num=0, xminorticks=false, yminorticks=false,
		every axis plot/.append style={thick, mark size=1.8pt},
	]
		\addplot[BrickRed, mark=*] coordinates {(4,0.005685) (6,0.043981) (8,0.244712) (10,1.083239) (12,4.023384) (14,12.868505)}; \addlegendentry{\textsc{Ground}, $m = 1$}
		\addplot[NavyBlue, mark=*] coordinates {(4,0.000282) (6,0.000384) (8,0.000385) (10,0.000379) (12,0.000408) (14,0.000425) (16,0.000439) (20,0.000519) (25,0.000429) (30,0.000446) (40,0.000450) (50,0.000483) (75,0.000540) (100,0.000606)}; \addlegendentry{\textsc{Linear}, $m = 1$}
		\addplot[BurntOrange, mark=diamond*, mark size=2.3pt] coordinates {(4,0.000077) (6,0.000212) (8,0.000251) (10,0.000266) (12,0.000284) (14,0.000311) (16,0.000291) (20,0.000345) (25,0.000357) (30,0.000368) (40,0.000438) (50,0.000459) (75,0.000519) (100,0.000646)}; \addlegendentry{\textsc{Binary}, $m = 1$}
		\addplot[BrickRed, dashed, mark=square*, mark options={solid, fill=white}] coordinates {(4,0.036845) (6,0.361730) (8,1.759378) (10,6.534014)}; \addlegendentry{\textsc{Ground}, $m = 2$}
		\addplot[NavyBlue, dashed, mark=square*, mark options={solid, fill=white}] coordinates {(4,0.001090) (6,0.001208) (8,0.001250) (10,0.001397) (12,0.001429) (14,0.001600) (16,0.001773) (20,0.003015) (25,0.003061) (30,0.003795) (40,0.005938) (50,0.010804) (75,0.021428) (100,0.035048)}; \addlegendentry{\textsc{Linear}, $m = 2$}
	\end{axis}
\end{tikzpicture}
	\caption{Median run time in seconds (on a log scale) over the five instances per domain size $N$ and number $m$ of action values to find a cardinality-minimal action set or to report that none exists.}
	\label{fig:runtime}
\end{figure}

\paragraph{Results.}
\Cref{tab:scalability} shows the results.
The \textsc{Ground} baseline grows exponentially, namely for $m = 1$ from $16$ calls at $N = 4$ to over $5\,400$ at $N = 14$, and for $m = 2$ from $73$ calls at $N = 4$ to almost $4\,000$ at $N = 10$, and does not finish beyond these sizes.
The lifted \textsc{Linear} search stays far below its worst case of $\binom{N + m}{m}$ calls and needs at most $9$ calls for $m = 1$ and $27$ calls for $m = 2$ on every instance.
The \textsc{Binary} variant needs at most $\lfloor \log_2(N+1) \rfloor + 2$ calls, i.e., fewer than ten at $N = 100$, matching \cref{cor:monotone}.
In the instances used for this evaluation, $f$ depends only on the histogram and not on $N$.
Hence, \textsc{Linear} stops at the same histogram for every $N \ge \abs{\boldsymbol h^\star}$, and its number of calls stays constant (\cref{fig:goal}).
\Cref{fig:runtime} shows the corresponding run times.
The run time of \textsc{Ground} grows exponentially and reaches a median of about $13$\,s for $m = 1$ at $N = 14$ and $6.5$\,s for $m = 2$ at $N = 10$, whereas \textsc{Linear} and \textsc{Binary} need less than $1$\,ms for $m = 1$ and \textsc{Linear} needs at most $35$\,ms for $m = 2$, even at $N = 100$.
For $m = 2$, the run time of \textsc{Linear} grows polynomially in $N$ although its number of calls stays constant, as each call sums over the histograms of the untreated individuals in the count-converted \ac{pf} over $\#_{E}[Com(E)]$ and $Rev$.
Our experiments emphasise that the search-space collapse (\cref{th:collapse,cor:collapse}) avoids the exponential blow-up of the propositional search.

\paragraph{Scope and limitations.}
So far, we have assumed that the given \ac{pcfg} is fully directed (i.e., all causal edge directions are specified).
The \textsc{LiftedCI} engine is able to handle partially directed \acp{pcfg} as well by returning the \emph{set} of intervention results over the edge orientations~\citep{Luttermann2024g}.
Running the count search per orientation extends all four queries to this setting.
Currently, the main limitation is the exchangeability assumption underlying the count collapse (i.e., the strict definition of exchangeable candidate spaces).
A natural next step is to allow candidate spaces in which not all candidates are exchangeable, e.g., candidates from several \acp{prv} or of a single \ac{prv} whose groundings the model treats differently due to constraints.
Within each group of exchangeable candidates, only the number of individuals receiving each value matters, so the search ranges over one histogram per group instead of a single histogram then.

\section{\uppercase{Conclusion}} \label{sec:conclusion}
We have studied goal-directed causal reasoning in relational domains: Given a causal model and a goal, we answer the question \emph{which} interventions an agent should perform to achieve it.
A central finding is that this problem, which is exponential in the number of candidate individuals in a propositional model, becomes tractable under lifting, because exchangeable individuals reduce the choice of an action \emph{set} to the choice of a \emph{count}.
A search over counts thereby answers all introduced goal-directed query types.
Additionally, the computed action sets stay interpretable: Each is a set of causal interventions whose effect on the goal is entailed by the underlying causal model.

\section*{\uppercase{Acknowledgements}}
This paper is an extended version of a paper accepted to the Proceedings of the 19th International Conference on Agents and Artificial Intelligence (ICAART 2027).
The original paper is presented at ICAART 2027 (\url{https://icaart.scitevents.org/?y=2027}).

\section*{\uppercase{Generative AI Declaration}}
During the preparation of this work, the authors used Claude Code (Anthropic) to discuss ideas and to draft and polish some text passages, as well as to create the implementation for the empirical evaluation.
After the usage of Claude Code, the authors reviewed and edited the content as needed and take full responsibility for the publication's content.

\bibliographystyle{apalike}
{\small
\bibliography{references}}

\clearpage
\section*{\uppercase{Appendix}}
% Reference appendix subsections as 'App. A' instead of 'Sec. 8.1'
\crefalias{subsection}{appendix}
\setcounter{subsection}{0}
\renewcommand{\thesubsection}{\Alph{subsection}}

\subsection{\uppercase{Additional Proofs}} \label{app:proofs}
The exchangeability required by \cref{lemma:exchangeability} is inherent in a \ac{pcfg}: Since the potentials of a \ac{pf} are shared across all of its groundings, relabelling individuals \emph{consistently with the constraints} does not alter the semantics of the \ac{pcfg}~\citep{Bui2013a,Niepert2014a}.
In this section, we first verify the claim underlying \cref{def:renaming} that any admissible renaming is in fact an automorphism and afterwards characterise admissibility syntactically.

\begin{theorem}[Admissible Renamings Are Automorphisms] \label{lemma:exchangeability_construction}
	Let $M = (\boldsymbol A \cup \boldsymbol G, \boldsymbol E, \boldsymbol \Phi)$ be a \ac{pcfg} and let $\boldsymbol \pi$ be an admissible renaming of $M$ (\cref{def:renaming}).
	Then, $\sigma_{\boldsymbol \pi}$ maps the ground factors of $\gr(M)$ onto themselves while preserving their potentials and preserves the directed edges of $\gr(M)$, so that $P_M \circ \sigma_{\boldsymbol \pi} = P_M$ and $\Pa(\sigma_{\boldsymbol \pi}(R), \gr(M)) = \sigma_{\boldsymbol \pi}(\Pa(R, \gr(M)))$ for every ground \ac{rv} $R \in \gr(\boldsymbol A)$.
\end{theorem}
\begin{proof}
	Let $\phi_k \in \gr(\phi_j(\mathcal A_j)_{| C_j})$ be a grounding of any factor $\phi_j(\mathcal A_j)_{| C_j} \in \boldsymbol \Phi$.
	By \cref{item:admissible_renaming_ii} of \cref{def:renaming}, it holds that $\sigma_{\boldsymbol \pi}(\phi_k) \in \gr(\phi_j(\mathcal A_j)_{| C_j})$, and as all groundings of a factor share a function definition, the image $\sigma_{\boldsymbol \pi}(\phi_k)$ carries the same potential table as $\phi_k$.
	If $\phi_j$ contains a count-converted \ac{prv} $\#_{L}[A(L)]$, the counted arguments of $\sigma_{\boldsymbol \pi}(\phi_k)$ are the images of those of $\phi_k$, possibly in a different order, and as the potential depends on the counted arguments only through the histogram of their values, which $\sigma_{\boldsymbol \pi}$ preserves, the potential table is preserved as well.
	Thus, $\sigma_{\boldsymbol \pi}$ permutes the ground factors of $M$ among themselves while preserving their potentials.
	As $P_M$ (\cref{eq:model_semantics}) is the normalised product of these ground factors, permuting the factors and the corresponding \acp{rv} leaves the product unchanged, so $P_M(\sigma_{\boldsymbol \pi}(\boldsymbol r)) = P_M(\boldsymbol r)$ for every assignment $\boldsymbol r$, i.e., $P_M \circ \sigma_{\boldsymbol \pi} = P_M$.
	Moreover, by \cref{def:pcfg}, every ground factor of $\phi_j(\mathcal A_j)_{| C_j}$ has as its child the grounding of the \ac{prv} that the outgoing directed edge of $g_j$ points to and the groundings of its remaining arguments as parents.
	Since $\sigma_{\boldsymbol \pi}$ maps every ground factor to a ground factor of the same function definition and every ground \ac{prv} to a grounding of the same \ac{prv}, children are mapped to children and parents to parents, which is the stated equivariance of the parent sets.
\end{proof}

As a consequence of \cref{lemma:exchangeability_construction}, consider a \ac{prv} $A(L_1, \ldots, L_j) \in \boldsymbol A$ and two of its groundings $A(\boldsymbol \ell)$ and $A(\boldsymbol \ell')$ with $\boldsymbol \ell = (\ell_1, \ldots, \ell_j)$ and $\boldsymbol \ell' = (\ell'_1, \ldots, \ell'_j)$.
If an admissible renaming $\boldsymbol \pi$ maps $\boldsymbol \ell$ to $\boldsymbol \ell'$, i.e., $\pi_{L_i}(\ell_i) = \ell'_i$ for all $i \in \{1, \ldots, j\}$, then $\sigma_{\boldsymbol \pi}$ maps $A(\boldsymbol \ell)$ to $A(\boldsymbol \ell')$ while leaving both $P_M$ and the causal structure of $M$ unchanged.
The groundings $A(\boldsymbol \ell)$ and $A(\boldsymbol \ell')$ are thus indistinguishable (exchangeable) in $M$, which is the sense in which we call individuals \emph{exchangeable} throughout this paper.

Admissibility itself is a semantic condition, but it can be checked syntactically on the constraints of $M$.

\begin{lemma}[Syntactic Criterion for Admissibility] \label{lemma:admissible_syntax}
	Let $M = (\boldsymbol A \cup \boldsymbol G, \boldsymbol E, \boldsymbol \Phi)$ be a \ac{pcfg} and let $\boldsymbol \pi = (\pi_L)_{L \in \boldsymbol L}$ be a renaming of $M$ (\cref{def:renaming}).
	For every constraint $C$ occurring in $M$ (that of a \ac{pf} or of a \ac{prv}) and every \ac{lv} $L$, let $S_{C, L} \subseteq \domain{L}$ denote the set of constants admitted for $L$ by $C$, and assume that each $C$ admits at least one grounding and restricts its \acp{lv} independently of each other, i.e., that $C$ admits exactly the tuples in $\times_L \, S_{C, L}$.
	Then, $\boldsymbol \pi$ is admissible if and only if every $\pi_L$
	\begin{enumerate}[label=(\arabic*), leftmargin=*]
		\item leaves every $S_{C, L}$ set-wise invariant, that is, $\{\pi_L(\ell) \mid \ell \in S_{C, L}\} = S_{C, L}$ (note that $\pi_L$ may still permute the elements within $S_{C, L}$), and
		\item fixes every constant $c \in \domain{L}$ that occurs explicitly at an argument position belonging to $L$ in some argument sequence $\mathcal A_j$, i.e., $\pi_L(c) = c$.
	\end{enumerate}
	In particular, if no constraint of $M$ restricts a \ac{lv} $L$ and no argument sequence names a constant from $\domain{L}$, every permutation of $\domain{L}$ yields an admissible renaming by the identity on all other \acp{lv}.
\end{lemma}
\begin{proof}
	Let $\boldsymbol \pi$ satisfy (1) and (2) and consider any grounding of a \ac{pf} $\phi_j(\mathcal A_j)_{| C_j} \in \boldsymbol \Phi$, obtained from $\phi_j(\mathcal A_j)$ by a substitution $\theta$ with $\theta(L) \in S_{C_j, L}$ for every \ac{lv} $L$ of $\mathcal A_j$.
	Applying $\sigma_{\boldsymbol \pi}$ replaces each entry $\theta(L)$ at an argument position belonging to $L$ by $\pi_L(\theta(L))$ and each explicitly named constant $c$ at such a position by $\pi_L(c)$, so the image is the grounding given by the substitution $L \mapsto \pi_L(\theta(L))$.
	By (1) it holds that $\pi_L(\theta(L)) \in S_{C_j, L}$ for every $L$, and by (2) the explicitly named constants are left in place.
	As $C_j$ admits exactly the tuples in $\times_L \, S_{C_j, L}$, a substitution is admitted by $C_j$ if and only if it maps each \ac{lv} $L$ to a constant in $S_{C_j, L}$. Hence, the substitution $L \mapsto \pi_L(\theta(L))$ is admitted by $C_j$ and the image is again a grounding of $\phi_j(\mathcal A_j)_{| C_j}$.
	If $\mathcal A_j$ contains a count-converted \ac{prv} $\#_{L}[A(L)]$, then $\theta$ does not substitute $L$, and the ground factor contains the groundings of $A(L)$ for all constants in $S_{C_j, L}$ as counted arguments, which $\sigma_{\boldsymbol \pi}$ maps onto themselves by (1), so the claim holds for such factors as well.
	Thus, $\sigma_{\boldsymbol \pi}(\gr(\phi_j)) \subseteq \gr(\phi_j)$, and as $\sigma_{\boldsymbol \pi}$ is injective and $\gr(\phi_j)$ is finite, equality holds, which is \cref{item:admissible_renaming_ii} of \cref{def:renaming}.
	For a \ac{prv} $A(L_1, \ldots, L_j)_{| C} \in \boldsymbol A$, $\sigma_{\boldsymbol \pi}$ maps a grounding $A(\ell_1, \ldots, \ell_j)$ with $\ell_i \in S_{C, L_i}$ to $A(\pi_{L_1}(\ell_1), \ldots, \pi_{L_j}(\ell_j))$, which is again a grounding of $A_{| C}$ as $\pi_{L_i}(\ell_i) \in S_{C, L_i}$ by (1) and $C$ admits exactly the tuples in $\times_L \, S_{C, L}$.
	By the same finiteness argument, $\sigma_{\boldsymbol \pi}(\gr(A_{| C})) = \gr(A_{| C})$, which is \cref{item:admissible_renaming_i} of \cref{def:renaming}.
	Therefore, $\boldsymbol \pi$ is admissible.

	Conversely, if some $\pi_L$ maps a constant of $S_{C, L}$ outside $S_{C, L}$ or moves a constant named explicitly in an argument sequence, then, as $C$ admits at least one grounding, some grounding of the \ac{pf} or \ac{prv} carrying $C$ is mapped outside its own set of groundings, so $\boldsymbol \pi$ is not admissible.

	It remains to show the special case in which no constraint of $M$ restricts a \ac{lv} $L$ and no argument sequence names a constant from $\domain{L}$.
	Let $\pi_L$ be any permutation of $\domain{L}$ and let $\pi_{L'}$ be the identity for all other \acp{lv} $L'$.
	As no constraint restricts $L$, it holds that $S_{C, L} = \domain{L}$ for every constraint $C$ in which $L$ occurs, so $\pi_L$ satisfies (1).
	As no constant of $\domain{L}$ is named explicitly, $\pi_L$ satisfies (2).
	For every other \ac{lv} $L'$, the identity $\pi_{L'}$ maps each $S_{C, L'}$ to itself and fixes every constant, so it satisfies (1) and (2) as well.
	Consequently, (1) and (2) hold for every component of $\boldsymbol \pi$, and therefore $\boldsymbol \pi$ is admissible by the first part of the proof.
\end{proof}

\end{document}